\documentclass[10pt,twocolumn,letterpaper]{article}
\usepackage[letterpaper,textwidth=6.875in,textheight=8.875in,top=1in,headheight=0pt,headsep=0pt,columnsep=0.3125in]{geometry}
\usepackage{times,xspace,graphicx,amsmath,amssymb,booktabs}
\usepackage[dvipsnames]{xcolor}
\usepackage[numbers,sort&compress]{natbib}
\usepackage[format=plain,labelformat=simple,labelsep=period,font=small]{caption}
\usepackage[font=footnotesize,skip=3pt,subrefformat=parens]{subcaption}
\usepackage[shortlabels,inline]{enumitem}
\usepackage{multicol,stfloats}
\usepackage[T1]{fontenc}
\usepackage{mathtools}
\usepackage{multirow}
\usepackage{array}
\usepackage{needspace}
\usepackage{amsthm}
\usepackage{microtype}
\usepackage{algorithm}
\usepackage{algpseudocode}
\definecolor{studentblue}{HTML}{236B8E}
\definecolor{gainblue}{HTML}{5C8FB3}
\definecolor{teacherpurple}{HTML}{7A5BA7}
\definecolor{eventteal}{HTML}{167D8D}
\definecolor{complementorange}{HTML}{C47B32}
\definecolor{pendinggray}{HTML}{64748B}
\usepackage[pagebackref,breaklinks,colorlinks,allcolors=studentblue]{hyperref}
\usepackage[capitalize,noabbrev]{cleveref}
\newcommand{\method}{HintFork\xspace}
\newcommand{\E}{\mathbb{E}}
\newcommand{\Var}{\operatorname{Var}}
\newcommand{\Cov}{\operatorname{Cov}}
\newcommand{\sg}{\operatorname{sg}}
\newcommand{\logit}{\operatorname{logit}}

\newtheorem{proposition}{Proposition}
\newtheorem{theorem}{Theorem}

\setlist[itemize]{noitemsep,leftmargin=*,topsep=0em}
\setlist[enumerate]{noitemsep,leftmargin=*,topsep=0em}
\makeatletter
\def\@maketitle{\newpage\null\vskip .375in
  \begin{center}
    {\Large\bfseries\@title\par}
    \vspace*{24pt}
    {\large\lineskip .5em\begin{tabular}[t]{c}\@author\end{tabular}\par}
    \vskip .5em\vspace*{12pt}
  \end{center}}
\def\abstract{\centerline{\large\bfseries Abstract}\vspace*{12pt}\noindent\itshape\ignorespaces}

\font\elevenbold=ptmb scaled 1100
\font\tenbold=ptmb scaled 1000
\def\@seccntformat#1{\csname the#1\endcsname.\enspace}
\def\section{\@startsection{section}{1}{\z@}{-10pt plus -2pt minus -2pt}{7pt}{\large\bfseries}}
\def\subsection{\@startsection{subsection}{2}{\z@}{-8pt plus -2pt minus -2pt}{5pt}{\elevenbold}}
\def\subsubsection{\@startsection{subsubsection}{3}{\z@}{-6pt plus -2pt minus -2pt}{3pt}{\tenbold}}
\makeatother
\newtheorem{budgetproposition}[proposition]{Worst-case optimality at every budget.\enspace Proposition}
\crefalias{budgetproposition}{proposition}
\title{Every Hint Is a Hypothesis:\\ Teaching Reasoning Without Imitation}
\hypersetup{pdftitle={Every Hint Is a Hypothesis: Teaching Reasoning Without Imitation},pdfauthor={Tengjun Huang, Yijie Xu, Fuxiang Zhai, Hui Xiong}}
\author{Tengjun Huang$^{1}$ \qquad Yijie Xu$^{1}$ \qquad Fuxiang Zhai$^{1}$ \qquad Hui Xiong$^{1,2}$\thanks{Corresponding author.} \\
$^{1}$\,The Hong Kong University of Science and Technology (Guangzhou) \\
$^{2}$\,The Hong Kong University of Science and Technology \\
{\small\texttt{thuang688@connect.hkust-gz.edu.cn}}}
\date{}
\begin{document}
\addtocontents{toc}{\protect\setcounter{tocdepth}{-1}}
\setcounter{footnote}{1}
\maketitle
\begin{abstract}
Multimodal reasoning data often contains information unavailable at test time, such as detailed annotations of visual facts and relationships. Supervised and distillation methods turn this information into targets. Conventional reinforcement learning from outcome rewards leaves such information unused and provides little feedback on rarely sampled reasoning paths. We propose \method, the first method that uses privileged information to design the student's experiments instead of its targets. At a prefix the student generated, a teacher uses additional facts to propose a short continuation. The student answers both with and without this proposal as its next step, and rewards for the final answers decide whether the proposal gains or loses credit. For any valid proposal, weighting both sides by the student's own probabilities gives an unbiased gradient estimate for the student's expected reward without using teacher probabilities. Sampling answers with and without the proposal estimates the credit for writing the proposal more precisely than a leave-one-out estimate from as many unstratified samples. When all answers are right or all are wrong, the question's reward history still credits the prefix. When one side's answers receive equal rewards, their gradient terms for full responses cancel exactly, provably skipping at least half of the corresponding backward passes per proposal in expectation. Trained on either Geometry3K or MMK12, \method outperforms all eleven baselines in both in-domain accuracy and mean accuracy across five out-of-distribution benchmarks, while using fewer training GPU hours than most baselines. Code is available at {\urlstyle{same}\url{https://github.com/seekerhuang/HintFork}}.
\end{abstract}

\section{Introduction}
\label{sec:intro}

\begin{figure}[t]
\centering
\includegraphics[width=\linewidth]{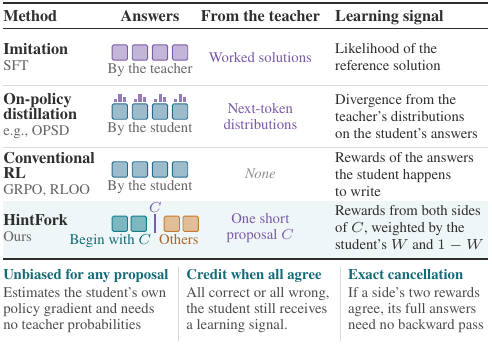}
\caption{\textbf{Privileged hints as experiments.} Imitation trains the student on the teacher's solutions, on-policy distillation (e.g., OPSD) trains its own answers toward a teacher's next-token distributions, and reinforcement learning (e.g., GRPO) uses rewards on the answers the student happens to write. In \method, a teacher with additional premises proposes one short continuation $C$. The student answers both after $C$ and from all other continuations, and weights their rewards by its own probabilities $W$ and $1-W$. The resulting policy gradient estimate is unbiased for every valid proposal. The bottom row lists three exact properties of this estimate.}
\label{fig:concept}
\end{figure}

Reinforcement learning with verifiable rewards has become a standard way to improve multimodal reasoning~\cite{shao2024deepseekmath,meng2025mmeureka,deng2025openvlthinker,huang2025visionr1,wang2025vlrethinker}. Training data for these tasks often contains more than final answers. A geometry problem may come with the lengths, angles, and complex geometric relationships that a careful reader would extract from its figure~\cite{lu2021intergps}, and many collections include worked solutions with detailed steps~\cite{chen2021geoqa,yang2025r1onevision}. At test time, however, the model receives only the image and question and must read such facts and reason from them by itself. \textbf{We ask: how can a student learn from this additional information to reason independently at test time?}

Prevalent methods differ in where this information enters learning. Imitation makes it the target~\cite{liu2023visualinstruction}. Supervised fine-tuning trains on worked solutions, on-policy self-distillation matches a teacher whose context holds the reference solution~\cite{zhao2026opsd}, and hint curricula place solution prefixes in the response and anneal them away~\cite{liu2025uft}. Matching such a teacher can differ from maximizing the student's own success~\cite{weihs2021bridging}, and errors in the teacher's information are copied along with its content. Reinforcement learning from rewards with group baselines~\cite{ahmadian2024rloo,shao2024deepseekmath,yu2025dapo} and its multimodal variants~\cite{liu2025noisyrollout,wang2026vgpo,lyu2026mbpo,song2026pivot} optimizes the student's own success but leaves the additional information unused. A step the student rarely takes, such as correctly reading a value it usually misreads, reveals its consequences only when sampled~\cite{yue2025does}.

\Needspace{2\baselineskip}
\method gives the information a third role: it determines which step the student tests (\cref{fig:concept}). Suppose a student finding the hypotenuse of a right triangle has written the prefix ``Since $\angle B$ is right, $AC^2=$''. A teacher given the additional premises $AB=6$, $BC=8$ and $\angle B=90^\circ$ proposes the next step ``$6^2+8^2$''. This proposal is our hint, a hypothesis that writing it next will help this student. To test it, the student completes the problem along two branches: continuations that begin with the hint, and every other continuation it could write at this point, including the equivalent ``$36+64$'' and the mistaken ``$6+8$''. This fork of the student's own continuations gives \method its name. Writing the hint then gains credit if the answers after it succeed more often than the others, and loses credit if they succeed less often.

\textbf{This test leaves the student's objective intact.} Together the two branches contain every continuation the student could write, and its expected reward averages their success rates, weighted by its probability of entering each. Sampling both branches and weighting their outcomes by these probabilities therefore gives an unbiased estimate of the gradient of the student's expected task reward given only the image and question, for every valid proposal (\cref{thm:complete}). \method updates the student with this estimate alone. No teacher probability enters this estimate, so any model, solver or annotator can propose hints, and each hint is valued by its consequences for the student. \textbf{Even a harmful hint is useful.} Had the teacher proposed ``$6+8$'' and the answers after it failed more often, the comparison would give that step negative credit. A hint is useful to the extent that its fork separates successful from failed answers.

The fork also changes what a fixed number of answers can measure and what learning from them costs. Unstratified sampling at the same point seldom enters a branch that the student rarely takes. Our stratified sampling design samples both branches equally, so it estimates the credit for writing the hint more precisely than leave-one-out credit from as many unstratified samples whenever outcomes vary (\cref{prop:N-precision}). When the answers within a branch receive the same reward, their gradient terms for full responses cancel exactly and need no backward pass. On each fork, this provably skips at least half of these backward passes in expectation. During training, accepted forks skip 87.0\% and 80.4\% of these backward passes on Geometry3K and MMK12.

We make five contributions:
\begin{itemize}
\setlength{\itemsep}{1pt}
\setlength{\parsep}{0pt}
\setlength{\topsep}{3pt}
\Needspace{4\baselineskip}
\item \textbf{\method is the first method to turn privileged hints into experiments by sampling both the hinted branch and its exact complement under the student's own policy.} Every hint thus becomes a hypothesis judged by its consequences.

\Needspace{6\baselineskip}
\item \textbf{We establish a complete and unbiased policy gradient estimator for any valid teacher proposal.} It unifies prefix, branch and completion credit using only the student's own probabilities and task rewards.

\Needspace{6\baselineskip}
\item \textbf{We show that a hint's value grows with how sharply its fork separates the student's outcomes, whether the hint helps or hurts.} Our stratified sampling design estimates the hinted step's credit more precisely than leave-one-out credit from as many unstratified samples. It is also worst-case optimal at every even budget.

\Needspace{6\baselineskip}
\item \textbf{Equal rewards within a branch save backward passes through full responses, and the prefix still receives credit when all rewards agree.} Against the question's reward history, the prefix gains credit when every answer succeeds and loses credit when every answer fails.

\Needspace{9\baselineskip}
\item \textbf{\method consistently outperforms all eleven baselines in both ID accuracy and mean accuracy across five OOD benchmarks.} Across the two training datasets (Geometry3K and MMK12), \method improves over the base model by 9.7--15.6 points in ID accuracy and 4.4--5.4 points in mean OOD accuracy. It further outperforms the strongest baselines by 2.3--3.8 ID points and 1.8--1.9 OOD points with fewer GPU hours than GRPO (\cref{tab:main}).
\end{itemize}

\section{HintFork}
\label{sec:method}
\begin{figure*}[t]
\centering
\includegraphics[width=\textwidth]{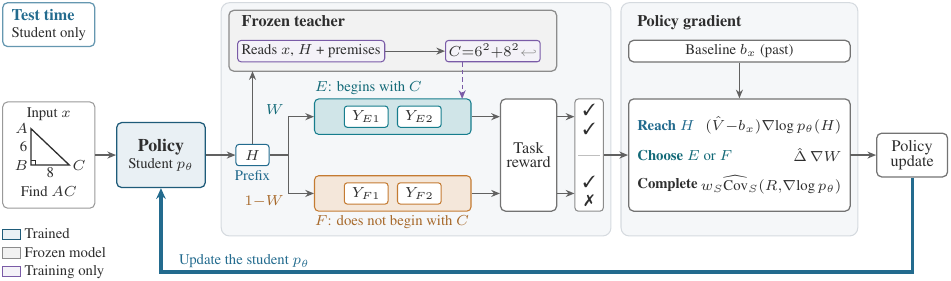}
\caption{\textbf{One \method training step.} From the image and question $x$, the student writes the prefix $H$. A frozen teacher reads the premises and proposes $C$. The student draws two answers in $E$ (beginning with $C$) and two in the exact complement $F$, including valid alternatives, and weights their rewards by $W$ and $1-W$. The policy gradient credits reaching $H$ against the history baseline $b_x$, choosing a region, and completing within it. Only the completion term needs backward passes through full answers, and it vanishes in a region whose two rewards agree (here, $E$). At test time the student receives only the image and question. Schematic $C=6^2{+}8^2$ includes a closing line break.}
\label{fig:method}
\end{figure*}

\subsection{Proposing a continuation from visual premises}
Let $x=(I,q)$ contain the input image and question, and let $p_\theta(Y\mid x)$ be the student's distribution over full responses, including termination at a fixed token cap. A fixed correctness function supplies $R_x(Y)\in\{0,1\}$. The student's learning objective is
\begin{equation}
J_x(\theta)=\E_{Y\sim p_\theta(\cdot\mid x)}R_x(Y).
\label{eq:objective}
\end{equation}
During training, each problem also has premises $a_x$: reviewed facts visible in the problem, such as a marked right angle or a labeled length. These observations retain their source labels and are selected from offline annotations by language models, with checks of final answers and targeted audits of their sources. Fields containing solutions, intermediate results or answers are excluded. The online teacher is a separate model, the frozen initial vision-language model given $a_x$. The student receives only $x$.

The student generates tokens until it reaches the first eligible assignment before any final answer. At that token boundary, the prefix ends with an expression or object followed by $=$ or $\approx$, with optional trailing whitespace. This stopping prefix $H$ depends only on tokens already generated. The teacher then receives $(x,a_x,H)$ and greedily decodes a proposal $C=(c_1,\ldots,c_L)$, a short mathematical continuation that ends with a closing delimiter. The delimiter completes the block: the proposal \texttt{3\textbackslash n} means ``write 3 and end the line'', which excludes continuations such as \texttt{30}. The proposal defines two continuation regions, the branches of the fork,
\begin{equation}
E=\{Y:Y\text{ begins with }HC\},\qquad F=E^c\mid H.
\label{eq:event}
\end{equation}
The event $E$ and its complement $F$ are defined by tokens, not by meaning: an equivalent expression or another correct solution lies in $F$ unless it begins with this $C$, and its reward still counts. Without a valid proposal, the student completes $H$ as a standard fallback with full task credit.

\subsection{Stratified sampling of continuations}
\Cref{fig:method} summarizes one training example. The student's probability of generating the proposal is
\begin{equation}
r_j=p_\theta(c_j\mid x,H,c_{<j}),\qquad W=\prod_{j=1}^L r_j,
\label{eq:mass}
\end{equation}
computed over the student's entire vocabulary, including the block's whitespace and delimiter. All student draws use this distribution at temperature 1 without truncation, so $W$ and the samples refer to the same law. The two samples per region determine what we observe; $W$ determines how much each region contributes to the student's objective.

Sampling from $E$ fixes $C$ and continues the student from $HC$. Rejection sampling of $F$ would waste draws when $W$ is large, so we partition $F$ by the first position that differs from $C$. The probability that the first mismatch occurs at position $j$ is
\begin{equation}
m_j=\left(\prod_{i<j}r_i\right)(1-r_j),\qquad
\sum_{j=1}^{L}m_j=1-W.
\label{eq:departure}
\end{equation}
We draw $j$ with probability $m_j/(1-W)$, emit $c_{<j}$, draw a different token from the renormalized student distribution at $j$, and resume generation. This yields exactly $p_\theta(Y\mid x,H,F)$, including departures that end the answer (supplement \hyperref[sec:app-complement]{Sec.~\ref*{sec:app-complement}}).

Each accepted proposal yields two independent answers $Y_{E1},Y_{E2}$ from $E$ and two $Y_{F1},Y_{F2}$ from $F$, all collected before one parameter update. Define
\begin{align}
\widehat Q_S&=\tfrac12(R_{S1}+R_{S2}),\quad S\in\{E,F\},\nonumber\\
\widehat\Delta&=\widehat Q_E-\widehat Q_F,\qquad
\widehat V=W\widehat Q_E+(1-W)\widehat Q_F.
\label{eq:estimates}
\end{align}
The gap $\widehat\Delta$ measures the consequence of writing $C$ at this prefix and can favor either region. No teacher probabilities enter these estimates.

\subsection{Estimating the student's policy gradient}
\label{sec:credit}
For a fixed $H,C$, let $Q_S=\E[R\mid x,H,S]$, $\Delta=Q_E-Q_F$, and $V=WQ_E+(1-W)Q_F$. Differentiating $V$ assigns credit to choosing a region and to completing the task within it. Because the student also generates $H$, the complete objective has an additional prefix term:
\begin{align}
\nabla J_x={}&\E_H\big[\underbrace{V s_H}_{\text{reach the prefix}}
+\underbrace{\Delta\nabla W}_{\text{choose a region}}\nonumber\\
&\qquad+\underbrace{W\nabla Q_E+(1-W)\nabla Q_F}_{\text{complete the reasoning}}\big],
\label{eq:decomposition}
\end{align}
where $s_H=\nabla\log p_\theta(H\mid x)$. The first term changes how often the student reaches $H$, weighted by the value of being there. The second favors whichever region succeeds more often. The third improves completions in any region that still mixes successful and failed reasoning.

Write $s(Y)=\nabla\log p_\theta(Y\mid x)$ for the full-sequence score function. Each $\nabla Q_S$ is the covariance of reward and score within region $S$, estimated without bias with denominator $n-1$, which is one for two samples. Our policy gradient estimator is
\begin{align}
\widehat G_{\rm nat}={}&(\widehat V-b_x)s_H+\widehat\Delta\nabla W\nonumber\\
&+\sum_{S\in\{E,F\}}w_S\sum_{i=1}^2
(R_{Si}-\widehat Q_S)s(Y_{Si}),
\label{eq:estimator}
\end{align}
with $w_E=W$ and $w_F=1-W$. Within each region the coefficients sum to zero, which cancels the prefix score and conditional normalization shared by both answers. Likelihoods of full responses given the image and question therefore suffice.

For each training example, we sample only one prefix, so the prefix term subtracts a history baseline, the running mean of earlier value estimates for the same question:
\begin{equation}
b_x^{(m)}=\frac{0.5+\sum_{k=1}^{m}\widehat V_x^{(k)}}{m+1}.
\label{eq:baseline}
\end{equation}
Baselines are read before a batch is collected and updated after its step. A fallback training example stores its single reward in place of $\widehat V$. Because $b_x$ is fixed before $H$ is drawn, it leaves the estimator unbiased. When all four sampled rewards equal $r$, the event and residual gradient terms vanish, but the prefix term keeps the coefficient $r-b_x$, which is nonzero whenever $r\ne b_x$, so the student can still learn to reach successful prefixes more often and to avoid prefixes that repeatedly fail.

For implementation, the first two terms of \cref{eq:estimator} need only likelihoods of $H$ and $HC$:
\begin{align}
L_{\rm short}={}&-\sg(W\widehat\Delta)\log p_\theta(HC\mid x)\nonumber\\
&-\sg(\widehat Q_F-b_x)\log p_\theta(H\mid x).
\label{eq:shortloss}
\end{align}
Because $\log p_\theta(HC\mid x)=\log p_\theta(H\mid x)+\log W$ and $W\widehat\Delta+\widehat Q_F=\widehat V$, its negative gradient reproduces those two terms. Its first line gives the joint likelihood of $HC$ positive credit when $\widehat\Delta>0$ and negative credit when $\widehat\Delta<0$, scaled by the student's own $W$. The observed outcomes therefore set the direction of this credit. Under shared parameters, the realized change in $W$ also depends on the other terms. $L_{\rm short}$ needs backward passes only through the short spans $H$ and $C$. The residual loss $L_{\rm residual}$, the score surrogate for the last line of \cref{eq:estimator}, needs backward passes through full responses. When the two answers in a region share a reward, both coefficients are zero and neither full-response row needs a backward pass; identical answers are merged first. The policy gradient loss is $L_{\rm nat}=L_{\rm short}+L_{\rm residual}$, and a standard fallback uses $-(R-b_x)\log p_\theta(Y\mid x)$.

The batch loss averages $L_{\rm nat}$ and the fallback losses over the actual questions. Proposals, sampled outcomes and surrogate coefficients are held fixed while likelihoods are replayed. At the collection policy, the negative gradient of the batch loss therefore averages the per-question estimates: \cref{eq:estimator} on accepted training examples and the standard score-function estimate on fallbacks.

\begingroup
\captionsetup{skip=6pt}
\brokenpenalty=10000
\setlength{\floatsep}{8pt plus 2pt minus 2pt}
\setlength{\textfloatsep}{12pt plus 2pt minus 3pt}
\setlength{\dblfloatsep}{8pt plus 2pt minus 2pt}
\setlength{\dbltextfloatsep}{12pt plus 2pt minus 3pt}
\section{What Makes a Hint Useful}
\label{sec:theory}
The proposal and its complement partition the student's own continuations, so every valid proposal gives a policy gradient estimate with the same expectation, $\nabla J_x$. The following result states this precisely.

\begin{theorem}[Unbiasedness of the policy gradient estimator]
\label{thm:complete}
Assume a finite capped answer space, a smooth student distribution with fixed support, a fixed reward function, and a causal stopping rule. Select $C$ before observing rewards from the conditional answers. For $0<W<1$, sample independently within each exact student region using the same parameter state as the scores. If $b_x$ is fixed by history recorded before sampling the prefix, then
\begin{equation}
\E[\widehat G_{\rm nat}\mid x,\text{history}]=\nabla J_x.
\label{eq:unbiased}
\end{equation}
The identity holds for every valid proposed token sequence, with a standard policy gradient fallback on paths without a valid event.
\end{theorem}

\noindent\textit{Proof sketch.}
Stopping prefixes partition full responses, so $J_x=\sum_Hp_\theta(H\mid x)V(H)$ and $\nabla J_x=\E_H[V s_H+\nabla V]$. Differentiating $V$ at fixed $H,C$ gives \cref{eq:decomposition}. Each $\nabla Q_S=\Cov_S(R,s(Y))$ is estimated without bias by the $n-1$ sample covariance, and $\E_H[b_xs_H]=b_x\nabla\sum_Hp_\theta(H\mid x)=0$ (supplement \hyperref[app:proofs]{Sec.~\ref*{app:proofs}}).\hfill$\square$

\label{sec:N-teacher}

The teacher therefore chooses which conditional comparison supplies that estimate. Fix $x$, $H$ and $C$ with $0<W<1$, and vary only the log odds $z=\log[W/(1-W)]$ of writing the proposal while the student's behavior inside each region stays fixed. The derivative $\partial V/\partial z=\rho\Delta$, with $\rho=W(1-W)$, is the event credit: the change in expected reward at $H$ when the student writes $C$ slightly more often. With $\sigma_S^2=\Var(R\mid H,S)$ for $S\in\{E,F\}$, the following result compares two estimates from four answers at the same $H$ and $C$.

\Needspace{11\baselineskip}
\begin{proposition}[Variance of the estimated event credit]
\label{prop:N-precision}
The split's estimate of $\partial V/\partial z$ from two answers per region has variance $\tfrac{\rho^2}{2}(\sigma_E^2+\sigma_F^2)$. The leave-one-out estimate from four unstratified samples at the same prefix has variance
\begin{equation*}
\begin{split}
\tfrac{\rho}{12}\big[(3-2W)\,\sigma_E^2+(1+2W)\,\sigma_F^2\qquad\\
+(3-10\rho)\,\Delta^2\big].
\end{split}
\end{equation*}
The second variance is strictly larger whenever the reward is not constant.
\end{proposition}

For every $W$ and every nonconstant reward, the split estimates event credit with at least $19.6\%$ lower variance than the leave-one-out estimate (\cref{fig:precision}).

With binary rewards and any even answer budget, equal allocation is also worst-case optimal for unbiased estimates of event credit, even among adaptive allocations. Unstratified sampling's minimax variance is $1/(4\rho)$ times as large, a gap that grows without bound as $W$ approaches 0 or 1 (supplement \hyperref[sec:app-event-precision]{Sec.~\ref*{sec:app-event-precision}}).

\begin{figure}[t]
\centering
\includegraphics[width=\linewidth]{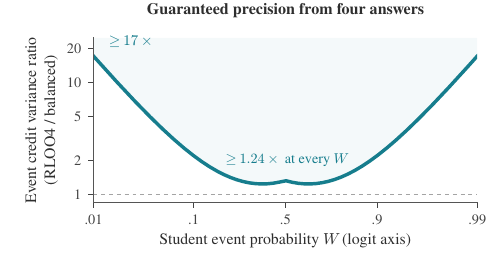}
\caption{\textbf{A lower bound on the variance ratio for event credit.} For every nonconstant reward distribution, the curve is an analytical lower bound on the variance of leave-one-out event credit from four unstratified samples divided by that of the split's event credit, at the same prefix and proposal. The control with unstratified sampling and \method use these estimates, respectively. The bound is at least $1.24$ and exceeds $17$ at $W=0.01$.}
\label{fig:precision}
\end{figure}

\paragraph{Equal allocation across branches.}
For fixed conditional laws with $\Delta\ne0$, the split's variance relative to $(\rho\Delta)^2$ is independent of $W$, while the leave-one-out estimate's relative variance grows as $1/\rho$ near either boundary (\cref{fig:precision}). The split's equal allocation is the classical design for comparing two groups. Weighting the regional means by $W$ and $1-W$ still recovers the expected reward at the prefix, and this estimate has at most twice the variance of the mean of four unstratified samples (supplement \hyperref[sec:app-event-precision]{Sec.~\ref*{sec:app-event-precision}}). The control with unstratified sampling measures how prefix, event and completion credit combine in training.

\paragraph{Local improvement in expected reward.}
Consider every small change of the student's continuation distribution at $H$ whose KL divergence from the current one is at most $\epsilon$. To leading order, the largest gain in $V$ is $\sqrt{2\epsilon\Var(R\mid H)}$, attained by tilting the distribution toward its rewarded answers. Now let only probability move between the regions, with both regional behaviors fixed. The divergence then equals the Bernoulli divergence of the event, $\tfrac12\rho\,\delta z^2$ to second order, and the largest gain is
\begin{equation}
\max_{\frac12 \rho\,\delta z^2\le\epsilon}\; \rho\Delta\,\delta z=\sqrt{2\epsilon\,\mathcal B},\qquad \mathcal B=\rho\Delta^2,
\label{eq:N-worth}
\end{equation}
attained by moving toward the region with more successes. When $\Var(R\mid H)>0$, the event direction therefore attains the fraction $\sqrt{\mathcal B/\Var(R\mid H)}$ of the best local gain. The squared share $\mathcal B/\Var(R\mid H)$ is also the fraction of reward variance explained by an answer's region, the squared cosine between the centred reward and the centred region indicator. A split is worth more when it is better aligned with the student's direction of improvement, whether its proposal helps or hurts. At fixed branch success rates the absolute gain still shrinks near either probability boundary, even when the split captures all of it.

\paragraph{Reward variation and backpropagation cost.}
For binary rewards the outcome variance splits as $V(1-V)=\mathcal B+WQ_E(1-Q_E)+(1-W)Q_F(1-Q_F)$, and the last two terms are what completion credit within each region must still learn. The independent differences between regions $d_i=R_{Ei}-R_{Fi}$ satisfy $\E[d_1d_2]=\Delta^2$, so $\rho\,d_1d_2$ estimates $\mathcal B$ without extra answers. Variation within each region also sets the full-response backpropagation cost, without the weights $W$ and $1-W$: on each accepted fork, a region's two full-response rows have nonzero coefficients only when its two sampled rewards differ, whatever the region's success rate, so before identical rows are merged
\begin{equation}
\begin{split}
&\E[N_{\rm long}\mid H,C]\\
&\quad=4\big[Q_E(1-Q_E)+Q_F(1-Q_F)\big]\le2.
\end{split}
\label{eq:rows}
\end{equation}
Of the four candidate rows for full responses on an accepted fork, at least half therefore need no backward pass in expectation. \Cref{tab:replay} reports the observed row and response token savings. A reward constant over every continuation in each region makes the expected count zero. Given the prefix and proposal, the policy gradient estimate then has no noise from sampling answers, because every sampled regional mean is exact and every residual coefficient is zero. If the two regions' rewards also differ, one region contains exactly the correct answers, and reweighting the regions attains the largest gain in $V$ at every KL radius, with $\mathcal B=V(1-V)>0$ (supplement \hyperref[sec:app-reward-geometry]{Sec.~\ref*{sec:app-reward-geometry}}). \Cref{fig:cost} measures the total training cost, including generation and updates on short sequences.

\begin{table*}[t]
\centering
\caption{\textbf{In-domain test accuracy and OOD transfer.} ID and OOD accuracy (\%) at the selected checkpoints. Bold: best accuracy. Base: Qwen2.5-VL-7B-Instruct. GPU h: GPU hours of the full training job on eight H20 GPUs.}
\label{tab:main}
\begingroup
\fontsize{6.8}{8.6}\selectfont
\setlength{\tabcolsep}{1.6pt}
\begin{tabular*}{\linewidth}{@{\extracolsep{\fill}}lrrrrrrrrrrrrrrrr@{}}
\toprule
&\multicolumn{8}{c}{Trained on Geometry3K}&\multicolumn{8}{c}{Trained on MMK12}\\
\cmidrule(lr){2-9}\cmidrule(lr){10-17}
Method & ID $\uparrow$ & \shortstack{Math\\Verse} & \shortstack{Math\\Vista} & \shortstack{Math\\Vision} & \shortstack{We\\Math} & \shortstack{Hallusion\\Bench} & \shortstack{OOD\\mean $\uparrow$} & \shortstack{GPU\\h $\downarrow$} & ID $\uparrow$ & \shortstack{Math\\Verse} & \shortstack{Math\\Vista} & \shortstack{Math\\Vision} & \shortstack{We\\Math} & \shortstack{Hallusion\\Bench} & \shortstack{OOD\\mean $\uparrow$} & \shortstack{GPU\\h $\downarrow$}\\
\midrule
Base & 38.60 & 48.45 & 66.60 & 25.69 & 63.22 & 63.30 & 53.45 & -- & 52.97 & 48.45 & 66.60 & 25.69 & 63.22 & 63.30 & 53.45 & -- \\
\addlinespace[2pt]
SFT & 38.27 & 40.23 & 60.70 & 20.59 & 48.10 & 66.14 & 47.15 & 13.153 & 44.80 & 43.30 & 63.30 & 21.97 & 50.75 & 69.19 & 49.70 & 14.620 \\
SFT+RLOO & 43.76 & 47.56 & 66.80 & 24.70 & 61.44 & 40.27$^*$ & 48.16$^*$ & 89.331 & 60.77 & 49.44 & 70.40 & 24.93 & 63.05 & 70.66 & 55.70 & 136.751 \\
\midrule
RLOO & 44.59 & 49.70 & 68.00 & 26.32 & 66.15 & 69.51 & 55.93 & 176.307 & 64.48 & 50.96 & 70.90 & 27.14 & 65.69 & 70.14 & 56.97 & 227.473 \\
GRPO & 45.92 & 50.51 & 68.50 & 26.41 & 66.26 & 67.61 & 55.86 & 175.789 & 64.73 & 51.60 & 70.40 & 27.11 & 66.55 & 69.61 & 57.05 & 298.391 \\
DAPO & 44.43 & 49.64 & 68.10 & 26.97 & 64.66 & 69.40 & 55.75 & 210.120 & 60.27 & 50.81 & 70.20 & 28.06 & 65.92 & 68.56 & 56.71 & 279.540 \\
\midrule
OPSD & 30.78 & 37.79 & 64.50 & 19.38 & 54.31 & 67.51 & 48.70 & 411.320 & 40.35 & 37.82 & 62.30 & 17.96 & 54.66 & 66.14 & 47.77 & 456.933 \\
UFT & 41.93 & 48.20 & 67.70 & 26.41 & 64.43 & 69.51 & 55.25 & 258.756 & 57.80 & 50.38 & 69.20 & 26.88 & 65.00 & 68.45 & 55.98 & 377.576 \\
\midrule
NoisyRollout & 41.10 & 48.71 & 67.70 & 27.11 & 64.54 & 64.77 & 54.56 & 138.684 & 54.33 & 48.53 & 67.10 & 26.88 & 63.91 & 67.40 & 54.76 & 155.396 \\
VGPO & 41.43 & 49.09 & 68.60 & 26.12 & 64.71 & 66.14 & 54.93 & 128.740 & 55.82 & 49.29 & 68.40 & 27.04 & 64.43 & 65.19 & 54.87 & 159.847 \\
MBPO & 39.43 & 47.87 & 67.00 & 26.15 & 62.93 & 63.62 & 53.51 & 68.54 & 55.20 & 48.32 & 67.00 & 25.56 & 63.74 & 64.77 & 53.88 & 73.69 \\
PIVOT & 41.10 & \textbf{51.09} & 69.60 & 26.15 & 63.74 & 69.40 & 56.00 & 434.22 & 58.17 & 49.42 & 68.80 & 26.81 & 63.05 & 69.72 & 55.56 & 493.53 \\
\midrule
\textbf{HintFork} & \textbf{48.25} & 50.61 & \textbf{71.40} & \textbf{28.16} & \textbf{68.79} & \textbf{70.45} & \textbf{57.88} & 133.609 & \textbf{68.56} & \textbf{53.50} & \textbf{71.30} & \textbf{29.38} & \textbf{69.08} & \textbf{70.98} & \textbf{58.85} & 140.651 \\
\bottomrule
\end{tabular*}

\endgroup
\par\smallskip
{\footnotesize\raggedright\noindent $^*$For SFT+RLOO trained on Geometry3K, many answers were scored incorrect due to formatting errors. Scoring answer content alone yields 69.30\% on HallusionBench and 53.96\% mean OOD accuracy.\par}
\end{table*}

\begin{figure*}[t]
\centering
\includegraphics[width=\textwidth]{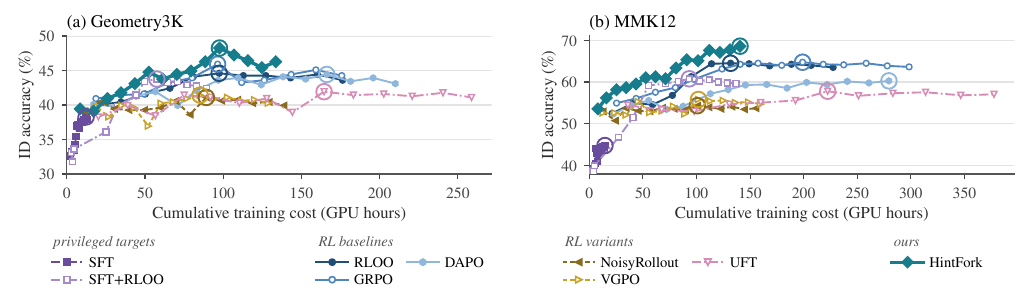}
\caption{\textbf{ID accuracy versus cumulative training GPU hours.} Rings mark each method's best ID accuracy.}
\label{fig:cost}
\end{figure*}

\section{Experiments}
\label{sec:experiments}

\begin{figure*}[t]
\begin{minipage}[t]{\columnwidth}
\vspace{0pt}
\captionsetup{type=figure}
\centering
\includegraphics[width=\linewidth]{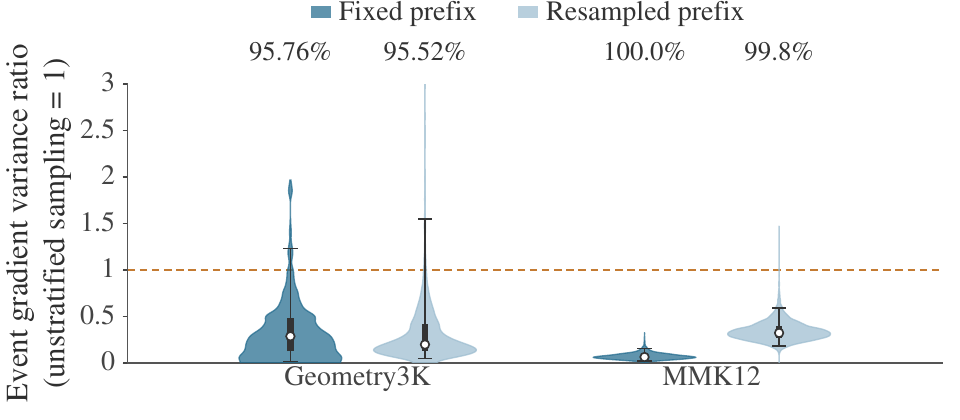}
\caption{\textbf{Event gradient variance under stratified and unstratified sampling.} Variance under \method divided by that under unstratified sampling on the evaluated subsets (dashed line: equal variance), with the prefix and proposal fixed or resampled in each repetition. Gradients cover all trainable parameters, before clipping and AdamW. Violins: 5,000 paired bootstrap resamples of the evaluated questions. White points: measured ratios. Bars: 25th--75th and 2.5th--97.5th percentiles. Percentages: share of bootstrap ratios below one.}
\label{fig:event-gradient-variance}
\end{minipage}\hfill
\begin{minipage}[t]{\columnwidth}
\vspace{0pt}
\captionsetup{type=figure}
\centering
\includegraphics[width=\linewidth]{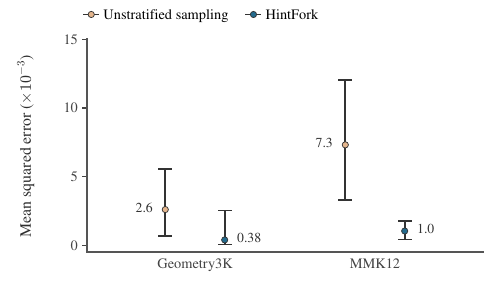}
\caption{\textbf{Mean squared error of the event credit estimate.} Mean squared error of the event credit from four answers at the same prefix and proposal, measured against a held-out reference on the evaluated subsets. Bars: approximate 95\% bootstrap intervals.}
\label{fig:event-credit-error}
\end{minipage}
\end{figure*}

\subsection{Experimental setup}
\begingroup
\widowpenalty=10000
\paragraph{Datasets and evaluation metrics.}
We train separate Qwen2.5-VL-7B-Instruct students~\cite{bai2025qwen25vl} on Geometry3K (2,101 training questions)~\cite{lu2021intergps} and on a fixed public 2,100-question subset of MMK12~\cite{meng2025mmeureka}. Their complete in-domain (ID) evaluation sets contain 601 and 808 questions. We evaluate transfer on five held-out benchmarks, MathVerse (3,940)~\cite{zhang2024mathverse}, MathVista (1,000)~\cite{lu2024mathvista}, MathVision (3,040)~\cite{wang2024mathvision}, WeMath (1,740)~\cite{qiao2024wemath}, and HallusionBench (951)~\cite{guan2024hallusionbench}, totaling 10,671 questions. Following NoisyRollout, MBPO, VGPO and PIVOT~\cite{liu2025noisyrollout,lyu2026mbpo,wang2026vgpo,song2026pivot}, we report mean out-of-distribution (OOD) accuracy by averaging the five benchmark accuracies with equal weights. At evaluation, every method receives only the original question and image and produces one greedy answer of at most 2,048 tokens. Model adjudication resolves unclear extractions on four transfer sets.

\par\endgroup

\paragraph{Training and comparisons.}
\method uses LoRA~\cite{hu2022lora} with rank 16, including the vision-language merger, with AdamW~\cite{loshchilov2019adamw} at an initial learning rate of $10^{-5}$ and batches of up to 32 questions. All reported runs train for up to 15 epochs, with early stopping after five consecutive epochs without improvement. SFT+RLOO uses SFT for its first four epochs and RLOO afterwards. \method uses reviewed premises, whereas SFT, SFT+RLOO, OPSD and UFT use full solutions. All methods use the same base model and adapters. Baselines use the training hyperparameters specified in their papers or open-source implementations. For GRPO, DAPO, RLOO, SFT, SFT+RLOO, OPSD and UFT, we use the same training hyperparameters, initialization and randomization settings as \method.

\paragraph{Evaluation and resources.}
We draw on the evaluation and checkpoint selection protocols of MBPO and related work~\cite{lyu2026mbpo,liu2025noisyrollout,wang2026vgpo,song2026pivot}. All methods use the same checkpoint selection rule, applied at each epoch. \Cref{tab:main} reports total training GPU hours on eight H20 GPUs. \Cref{fig:cost} uses cumulative cost at each checkpoint.

\begin{table}[b]
\centering\small
\caption{\textbf{Sampling and teacher premises.} Accuracy (\%). Improvements over Base are shown in blue (percentage points).}
\label{tab:ablation}
\setlength{\tabcolsep}{3pt}
\begin{tabular*}{\linewidth}{@{\extracolsep{\fill}}lcccc@{}}
\toprule
&\multicolumn{2}{c}{Train: Geo}&\multicolumn{2}{c}{Train: MMK12}\\
\cmidrule(lr){2-3}\cmidrule(lr){4-5}
Training variant&ID&OOD&ID&OOD\\
\midrule
Base & 38.60 & 53.45 & 52.97 & 53.45 \\
\midrule
Unstratified sampling & 42.93 & 54.90 & 64.73 & 56.10 \\
No additional premises & 43.43 & 55.79 & 62.50 & 55.91 \\
\addlinespace[2pt]
\textbf{HintFork} & \textbf{48.25} & \textbf{57.88} & \textbf{68.56} & \textbf{58.85} \\[-1pt]
 & {\scriptsize\textcolor{gainblue}{(+9.65)}} & {\scriptsize\textcolor{gainblue}{(+4.43)}} & {\scriptsize\textcolor{gainblue}{(+15.59)}} & {\scriptsize\textcolor{gainblue}{(+5.40)}} \\
\bottomrule
\end{tabular*}

\end{table}

\subsection{Accuracy and training cost}
On Geometry3K and MMK12, \method exceeds GRPO, the strongest baseline in ID accuracy, by 2.3 and 3.8 points (\cref{tab:main}). In mean OOD accuracy, it leads the strongest baselines, PIVOT and GRPO, by 1.9 and 1.8 points. Transfer tracks where the training information enters learning. RLOO, GRPO and DAPO raise mean OOD accuracy above Base on both sources. The four baselines that learn from full solutions transfer worse than RLOO, GRPO and DAPO and often fall below Base. ID accuracy can hide this gap. On Geometry3K, SFT+RLOO nearly matches RLOO's ID accuracy, yet its mean OOD accuracy stays near SFT's, 7.8 points below RLOO (1.3 points on MMK12). \method instead uses privileged premises only to choose which step to test, and its update remains an unbiased estimate of the student's policy gradient (\cref{thm:complete}).

In \cref{fig:cost}, \method first exceeds GRPO's best ID accuracy after 88.5 and 91.0 GPU hours, whereas GRPO needs 96.4 and 199.0 GPU hours to reach it. Full \method jobs use 24\% and 53\% fewer GPU hours than GRPO's. OPSD peaks below Base at epoch 2 and falls to 4\% by epoch 7 on both sources. A possible explanation is weakened corrective supervision: OPD-Aha shows that erroneous student prefixes can steer the teacher away from visual evidence~\cite{qiu2026opdaha}.

\subsection{Sampling and teacher premises}

In \cref{tab:ablation}, unstratified sampling keeps the informed proposals and the same expected gradient (supplement \hyperref[sec:stratified-comparison]{Sec.~\ref*{sec:stratified-comparison}}) but measures their consequences less precisely (\cref{fig:event-credit-error,fig:event-gradient-variance}). Removing the premises keeps stratified sampling but leaves the proposer only the image, question and student prefix. Removing either component lowers ID accuracy by 3.8 to 6.1 points and mean OOD accuracy by 2.1 to 3.0 points.

\paragraph{Variance and mean squared error.}
We randomly sample a subset of 64 questions from each training set and keep a trained \method student frozen. We repeat the experiment three times per question. Both methods draw four answers after the same prefix and accepted proposal. Unstratified sampling places answers in proportion to $W$ and $1-W$, so when one branch is rare, its event credit is usually zero. Across the evaluated MMK12 proposals, \method's event credit has about one seventh of unstratified sampling's mean squared error (\cref{fig:event-credit-error}). For the event gradient, this credit times $\nabla z$, fixing the prefix and proposal leaves only the answers random, as in \cref{prop:N-precision}. \method's variance on the displayed MMK12 questions is then $0.06$ times unstratified sampling's (\cref{fig:event-gradient-variance}). Resampling the prefix and proposal, as in training, adds variation in which step is tested. Both estimators have the same mean at every prefix and proposal, so they share this variation, which is part of \method's total variance. With resampling, that total is $0.32$ times unstratified sampling's. Sampled answers therefore cause most of unstratified sampling's variance, and balanced answers reduce this part. Geometry3K's displayed questions show the same ordering. Learning from both sides of a hint thus turns the same answer budget into a far sharper signal of whether to write it.

\method skips 87.0\% and 80.4\% of full-response rows on accepted forks (\cref{tab:replay}). Most accepted forks thus contribute only prefix and event credit, with the policy gradient estimate unchanged. Over 80\% of proposals have $0.01\le W\le0.99$ (\cref{tab:event-probabilities}), so the teacher mostly proposes steps the student finds plausible but not certain.

\begin{table}[t]
\centering\small
\caption{\textbf{Responses and tokens skipped during backpropagation.} Accepted forks: percentage of training examples. Row and token savings: accepted forks before duplicate merging.}
\label{tab:replay}
\begingroup
\setlength{\tabcolsep}{3pt}
\begin{tabular}{@{}lrrr@{}}
\toprule
Training set&\shortstack{Accepted\\forks (\%)}&\shortstack{Response rows\\skipped (\%)}&\shortstack{Response tokens\\saved (\%)}\\
\midrule
Geometry3K & 75.14 & 87.04 & 85.44 \\
MMK12 & 56.09 & 80.40 & 77.34 \\
\bottomrule
\end{tabular}
\endgroup

\end{table}
\label{sec:mechanism}
\begin{table}[t]
\centering\small
\caption{\textbf{Event probabilities.} Student probability $W$ of writing the proposal next.}
\label{tab:event-probabilities}
\begin{tabular}{@{}lrr@{}}
\toprule
Statistic&Geometry3K&MMK12\\
\midrule
Median $W$ & 0.681 & 0.748 \\
$W<0.01$ (\%) & 0.85 & 1.20 \\
$W>0.99$ (\%) & 8.18 & 14.94 \\
\bottomrule
\end{tabular}

\end{table}

\raggedbottom
\section{Related Work}
\label{sec:related}
\paragraph{Distillation and teacher guidance.}
Learning with privileged information uses additional information during training~\cite{vapnik2009privileged,lopezpaz2016unifying}. Distillation trains students to match a teacher's predictions~\cite{hinton2015distilling}. When a teacher sees more than its learner, matching the teacher can differ from maximizing the learner's return~\cite{weihs2021bridging}. On-policy distillation uses teacher predictions on student rollouts~\cite{zhao2026opsd,agarwal2024gkd,bousselham2025vold,liu2026vaopd}. UFT combines supervised and reinforcement fine-tuning through a hint curriculum~\cite{liu2025uft}. BREAD branches from expert solution prefixes when few sampled answers succeed~\cite{zhang2025bread}. Guide reweights rollouts with hints by the ratio of token probabilities without and with hints~\cite{nath2025guide}. LUFFY mixes expert and student traces through regularized importance sampling~\cite{yan2025luffy}. \method uses privileged premises to define exact conditional regions of the student's distribution given only the image and question.

\paragraph{Learning visual reasoning from rewards.}
Reinforcement learning has improved visual reasoning and image generation~\cite{zhang2025r1vl,zhai2026latentaction}. RLOO, GRPO, and DAPO learn from rewards on sampled full responses~\cite{ahmadian2024rloo,shao2024deepseekmath,yu2025dapo}. NoisyRollout adds clean and noisy visual rollouts~\cite{liu2025noisyrollout}. VGPO reweights advantages using visual guidance~\cite{wang2026vgpo}. MBPO organizes branching reasoning, segment credit, and replay~\cite{lyu2026mbpo}. PIVOT uses historical experience anchors and token-level advantages guided by visual evidence~\cite{song2026pivot}. \method instead defines a short literal event, measures its probability under the student's own policy, and samples both the event and its exact complement.

\paragraph{Policy gradient estimation.}
The policy gradient derivation builds on score-function gradients~\cite{williams1992reinforce,sutton1999policygradient,mohamed2020montecarlo}, stratified sampling~\cite{owen2013montecarlo}, and control variates~\cite{greensmith2004variance,tucker2017rebar,grathwohl2018relax}. MAPO separates the reward gradient between a memory buffer and its complement, using their exact probability masses~\cite{liang2018mapo}. Rao-Blackwellized discrete gradients sum high-probability categories exactly while sampling the rest~\cite{liu2019rao}. Here a teacher proposes a literal continuation at a prefix generated by the student. We sample its exact complement by the first token that differs and assign complete credit around the stopping point. TISD distills privileged targets after branching with teacher guidance~\cite{lee2026tisd}. MInTRL learns from outcome rewards after local corrections through advantage regression~\cite{chen2026mintrl}. AOPD weights teacher actions by their advantages under the student~\cite{sabbaghi2026aopd}. Our estimator within each region is a sample covariance, equivalently a leave-one-out baseline~\cite{kool2019baseline,ahmadian2024rloo}. Reinforcement learning conditioned on hints omits the exact complement.

\Needspace{14\baselineskip}
\section{Discussion and Conclusion}
\label{sec:discussion}
\method turns teaching into the design of experiments on the student's own reasoning. Any valid proposal yields an unbiased estimate of the same student policy gradient, decoupling proposal generation from policy optimization. Models, human experts, symbolic solvers and visual tools can all contribute hypotheses, while the student's own probabilities and outcomes determine what it learns. Our results demonstrate that privileged visual information used in this way improves both in-domain reasoning and out-of-distribution transfer.

Beyond learning from hints, \method opens a path toward learning which hints to seek. The same four answers used to update the student also provide an unbiased estimate of the reward variance explained by the fork. This quantity characterizes the local reward gain attainable by reallocating probability between branches under a small KL budget. Combining these measurements with computational costs could enable adaptive experiment design, allowing the proposer to learn where to branch, what to test and how many answers to sample as the student's reasoning evolves. A natural next step is to learn how to ask better questions of the student's own reasoning.

\par
\label{maintextend}
\clearpage
\endgroup
\pdfbookmark[1]{References}{paper.references}
\clearpage
\appendix
\addtocontents{toc}{\protect\setcounter{tocdepth}{2}}
\setcounter{equation}{0}
\setcounter{figure}{0}
\setcounter{table}{0}
\setcounter{proposition}{0}
\setcounter{theorem}{0}
\renewcommand{\theHproposition}{appendix.\arabic{proposition}}
\renewcommand{\theHtheorem}{appendix.\arabic{theorem}}
\renewcommand{\theequation}{S\arabic{equation}}
\renewcommand{\thefigure}{S\arabic{figure}}
\renewcommand{\thetable}{S\arabic{table}}
\renewcommand{\theproposition}{S\arabic{proposition}}
\renewcommand{\thetheorem}{S\arabic{theorem}}
\onecolumn
\begingroup
\setcounter{tocdepth}{2}
\renewcommand{\contentsname}{Appendix Contents}
\hypersetup{linktoc=all,linkcolor=studentblue}
\begin{center}
\begin{minipage}{.85\textwidth}
\pdfbookmark[1]{Appendix Contents}{appendix.contents}
\tableofcontents
\end{minipage}
\end{center}
\endgroup
\twocolumn[{
\section{Notation and Training Algorithm}
\label{app:algorithm}
At the student's prefix, the teacher uses visual premises to propose a step before either branch is sampled. The student tests that step against its alternatives through final rewards and weights the update with its own branch probabilities.\par\medskip
}]

\subsection{Notation}
\label{sec:app-notation}
\begingroup
\small
\renewcommand{\arraystretch}{1.13}
\noindent\begin{tabular}{@{}p{.195\columnwidth}@{\hspace{.045\columnwidth}}>{\raggedright\arraybackslash}p{.76\columnwidth}@{}}
\toprule
\textbf{Symbol} & \textbf{Meaning}\\
\midrule
$x=(I,q)$ & Problem images and question.\\
$a_x$ & Reviewed premises available to the teacher during training.\\
$p_\theta,\ \theta_t$ & Student policy and the parameters held fixed during collection. Gradients are evaluated~at~$\theta=\theta_t$.\\
$H,\ T_H$ & Student prefix and its causal stopping time.\\
$C$ & Teacher's proposed token block $(c_1,\ldots,c_L)$.\\
$Y,\ R_x(Y)$ & Complete, length-capped student answer and its binary final reward.\\
\midrule
$E,\ F$ & Continuations after $H$ that begin with $C$ ($E$), and all other continuations ($F$).\\
$r_j,\ W$ & $r_j=p_{\theta_t}(c_j\mid x,H,c_{<j})$. The probability of the entire block is $W=\prod_j r_j$.\\
$w_E,\ w_F$ & Branch probabilities $W$ and $1-W$, both positive at an accepted fork.\\
$Q_S,\ \Delta$ & Mean reward $\E[R_x(Y)\mid x,H,S]$ in branch $S$, and the gap $Q_E-Q_F$.\\
$V$ & Prefix value $WQ_E+(1-W)Q_F$.\\
$b_x$ & $(0.5+\sum_{k=1}^{m}\widehat V_x^{(k)})/(m+1)$ after $m$ past visits to $x$ (main paper, \hyperref[eq:baseline]{Eq.~\ref*{eq:baseline}}).\\
\midrule
$s_H$ & Prefix score $\nabla_\theta\log p_\theta(H\mid x)$.\\
$s_Y=s(Y)$ & Full-response score function $\nabla_\theta\log p_\theta(Y\mid x)$.\\
$J_x,\ \widehat G_{\rm nat}$ & Expected reward on $x$ and the policy gradient estimate in \eqref{eq:sfull}.\\
$z,\ \rho$ & Proposal log odds $\log[W/(1-W)]$ and branch indicator variance $W(1-W)$.\\
$\sigma_S^2,\ \mathcal B$ & Reward variance within branch $S$, and the variance $\mathcal B=\rho\Delta^2$ explained by the split.\\
\bottomrule
\end{tabular}\par
\endgroup
\smallskip\noindent
Hats on $Q_S$, $\Delta$, and $V$ denote estimates from the current answers. Unstratified sampling draws directly from the student policy given the input and any prefix already written.

\paragraph{Student and teacher.}
The student uses the initial Qwen2.5-VL-7B-Instruct base~\cite{bai2025qwen25vl} with trainable LoRA adapters~\cite{hu2022lora}. The teacher disables those adapters, receives the input, $H$, the premises, and an instruction to complete the mathematical slot, and decodes its proposal greedily. The offline annotation models that supplied reviewed premises are a separate preparation stage. Full solutions and gold answers are not included in the premises provided to the teacher.

\newpage
\subsection{Training algorithm}
\label{sec:app-training}
\begingroup
\setlength{\intextsep}{0pt}
\algrenewcommand{\algorithmicindent}{1.05em}
\algrenewcommand{\algorithmicrequire}{\textbf{Input:}}
\algrenewcommand{\algorithmicensure}{\textbf{Output:}}
\begin{algorithm}[H]
\caption{One HintFork policy update}
\label{alg:train}

\small
\begin{algorithmic}[1]
\Require Batch $\mathcal X_t$, student $p_{\theta_t}$, teacher, premises, histories.
\Ensure Student parameters $\theta_{t+1}$ and updated histories.
\State Read all $b_x$ before sampling.
\For{$x\in\mathcal X_t$}
  \State Generate $H$ under $p_{\theta_t}$ up to $T_H$.
  \State At a slot with premises, ask the teacher for $C$.
  \State For a valid $C$, set $W\gets r_1r_2\cdots r_L$.
  \If{a fork with $0<W<1$ is available}
    \State Draw $Y_{E1},Y_{E2}$ by completing $HC$.
    \State Draw $Y_{F1},Y_{F2}$ by first mismatch (\hyperref[sec:app-complement]{\S\ref*{sec:app-complement}}).
    \State $R_{Si}\gets R_x(Y_{Si})$ for $S\in\{E,F\}$.
    \State $\widehat Q_S\gets (R_{S1}+R_{S2})/2$, \enspace $\widehat\Delta\gets\widehat Q_E-\widehat Q_F$.
    \State $(w_E,w_F)\gets(W,1-W)$, \enspace $\widehat V_x\gets\sum_S w_S\widehat Q_S$.
    \State Weight $H$ by $\widehat Q_F-b_x$ and $HC$ by $W\widehat\Delta$.
    \State Weight each full answer $Y_{Si}$ by $w_S(R_{Si}-\widehat Q_S)$.
  \Else
    \State $Y\gets H$. Continue $Y$ under $p_{\theta_t}$ if unfinished.
    \State $\widehat V_x\gets R_x(Y)$. Weight $Y$ by $\widehat V_x-b_x$.
  \EndIf
\EndFor
\State Sum weights of identical token sequences $u$ for each $x$.
\State Compute the loss using sequences with nonzero total weight~$\alpha_{x,u}$.
\Statex \hspace{\algorithmicindent}$\displaystyle L(\theta)=-\frac{1}{|\mathcal X_t|}\sum_{(x,u)}\sg(\alpha_{x,u})\log p_\theta(u\mid x).$
\State Update student parameters.
\State Append each $\widehat V_x$ to its question history.
\end{algorithmic}
\end{algorithm}
\endgroup
\smallskip\noindent
At a fixed fork, all four draws are independent, with \({Y_{Si}\sim p_{\theta_t}(\cdot\mid x,H,S)}\). For $F$, draw the first mismatch position, choose a different token there, and complete the answer. The loss weights are held fixed during differentiation (Eq.~\eqref{eq:ssurrogate}). Equal rewards within a branch cancel both full-answer weights.

\smallskip\noindent\textbf{Where to fork.}\enspace
A natural place to fork is where the student has chosen a line of reasoning but has yet to decide how to use a visual fact. In \hyperref[fig:method]{Fig.~\ref*{fig:method}}, the prefix $AC^2=$ identifies what to compute while leaving open how the side lengths enter the calculation. The teacher's proposal $6^2+8^2$ thus addresses a choice within the student's own reasoning, and its value is determined by the final rewards on both branches. More generally, the stopping rule determines where to test a reasoning choice, and the proposal determines what to test. Under the conditions of \hyperref[thm:complete]{Theorem~\ref*{thm:complete}}, any bounded causal stopping rule (\cref{sec:stopped-prefixes}) and valid proposal fixed before either branch is sampled yield an unbiased estimate of the same policy gradient.

\smallskip\noindent\textbf{Prefix and proposal selection.}\enspace
We use mathematical assignment boundaries to locate such choices. After each new token, we check whether the student's prefix ends with an object or expression followed by $=$ or $\approx$, allowing trailing whitespace already generated. The search stops at the first such boundary, EOS, a final-answer marker, or the 512-token search limit.

The teacher decodes greedily for at most 32 tokens. We accept a block with balanced mathematical structure, a closing delimiter, no EOS, and room for continuation within the 2,048-token response limit. Matching is exact at the token level, including spelling, whitespace, and the closing delimiter. For example, a proposal consisting of \texttt{6} followed by a newline does not match \texttt{65}. We construct at most one fork per training example. Without a slot, premises, or a valid proposal, the student completes its answer from the same prefix using the standard policy gradient estimator.

\par\smallskip
\begingroup
\ifdefined\nolinenumbers\nolinenumbers\fi
\noindent\begin{minipage}{\columnwidth}
\captionsetup{position=top,singlelinecheck=false,skip=4pt}
\captionof{table}{\textbf{Scope and guarantees of \method.}}
\label{tab:scope-guarantees}
\small
\renewcommand{\arraystretch}{1.15}
\begin{tabular}{@{}>{\raggedright\arraybackslash}p{.220\linewidth}@{\hspace{.020\linewidth}}>{\raggedright\arraybackslash}p{.607\linewidth}@{\hspace{.018\linewidth}}>{\raggedleft\arraybackslash}p{.135\linewidth}@{}}
\toprule
\textbf{Property} & \textbf{Guarantee} & \textbf{Proof}\\
\midrule
Objective & Unbiased estimate of the student's full policy gradient. &
  \hyperref[eq:sfull]{Eq.~\ref*{eq:sfull}}\\
Proposals & Any valid proposal, regardless of its quality. &
  \hyperref[sec:history-estimator]{\S\ref*{sec:history-estimator}}\\
Stopping rule & Any bounded causal stopping rule. &
  \hyperref[sec:stopped-prefixes]{\S\ref*{sec:stopped-prefixes}}\\
Event scope & Single token block or finite prefix-tree event. &
  \hyperref[par:finite-prefix-events]{\S\ref*{sec:app-complement}}\\
Sampling & Exact sampling from the complement without rejection. &
  \hyperref[eq:scomplement]{Eq.~\ref*{eq:scomplement}}\\
\addlinespace[3pt]
Event credit precision & At least 19.6\% lower variance than RLOO with four samples when rewards vary. &
  \hyperref[eq:sfourbound]{Eq.~\ref*{eq:sfourbound}}\\
Allocation optimality & Minimax event credit variance at every even budget. &
  \hyperref[prop:minimax]{Prop.~\ref*{prop:minimax}}\\
\addlinespace[3pt]
Residual cancellation & Skips at least half the residual rows on average with two independent binary draws per branch. &
  \hyperref[prop:skipfraction]{Prop.~\ref*{prop:skipfraction}}\\
Prefix credit & Preserves prefix credit even when all rewards agree. &
  \hyperref[app:samplecounts]{\S\ref*{app:samplecounts}}\\
\bottomrule
\end{tabular}
\end{minipage}\par
\endgroup

\section{Complete Policy Gradient Estimator: Full Proof}
\label{app:proofs}
Fix a question, the current parameters, and the history preceding the draw. Assume a finite response horizon, a differentiable distribution with fixed support, a bounded reward without direct parameter dependence, a bounded causal stopping rule, a block chosen before observing future outcomes, and exact independent conditional draws. Hold the realized event definition fixed in each derivative. These assumptions justify exchanging derivatives and finite sums.

\subsection{Stopped prefixes partition full responses}
\label{sec:stopped-prefixes}
For each full response $Y$, the causal rule selects one prefix $H$. The set $\mathcal H$ of possible stopped prefixes is exhaustive and prefix-free when terminal paths are included. A nonterminal stopped prefix has probability $p_\theta(H\mid x)$; the stopping decision contributes no additional random factor. Therefore
\begin{equation}
J_x=\sum_{H\in\mathcal H}p_\theta(H\mid x)V_\theta(H),\quad
\sum_{H\in\mathcal H}p_\theta(H\mid x)=1.
\label{eq:sstop}
\end{equation}
Differentiation yields
\begin{equation}
\nabla J_x=\E_H[V(H)s_H+\nabla V(H)].
\label{eq:sstopgradient}
\end{equation}
For a prefix already terminated by EOS or the cap, $V(H)=R_x(H)$ and the conditional derivative vanishes. For a nonterminal prefix without an accepted event, a continuation sampled from the student with full sequence score estimates this same contribution. An event can thus be selected using $H$ and information available before conditional sampling, with the standard policy gradient estimator covering fallback paths.

\subsection{Exact sampling from the complement}
\label{sec:app-complement}
Let $r_j=p_\theta(c_j\mid x,H,c_{<j})$. Every complement continuation has a unique first departure at $j\le L$. These disjoint departure events have masses
\begin{align}
m_j&=\Bigl(\prod_{i<j}r_i\Bigr)(1-r_j),\nonumber\\
\sum_jm_j&=1-\prod_jr_j=1-W.
\end{align}
We compute $\log(1-W)$ in FP64 as the log-sum-exp of the log masses $\log m_j$. The probability of sampling a tail $Z$ with its first departure at $j$ is
\begin{align}
&\frac{m_j}{1-W}\,
\frac{p_\theta(z_j\mid x,H,c_{<j})}{1-r_j}\,
p_\theta(z_{>j}\mid x,H,c_{<j},z_j)\nonumber\\
&\quad=\frac{p_\theta(Z\mid x,H)}{1-W}
=p_\theta(Z\mid x,H,F).
\label{eq:scomplement}
\end{align}
The common $1-r_j$ factors cancel. This identity includes EOS departures; there are then no subsequent tail tokens. The block is validated against the remaining total horizon, so truncated answers remain in the same finite probability space. Sampling $E$ by fixing $C$ and completing from $HC$ gives its corresponding conditional law.

\paragraph{Finite unions of prefix events.}
\label{par:finite-prefix-events}
Several written forms of a reasoning step can be tested together. In \hyperref[fig:method]{Fig.~\ref*{fig:method}} of the main paper, one branch could include $6^2{+}8^2$ and $36{+}64$, each followed by a line break. At a prefix $H$, a finite set of proposed token blocks $C_1,\ldots,C_K$ defines the union
\[
E=\bigcup_{k=1}^{K}\{Y:Y\text{ begins with }HC_k\}.
\]
The complement contains every other continuation from $H$. Removing any string that extends a shorter candidate leaves the union unchanged. The remaining prefix events are disjoint, so their probabilities sum to $W$ and their gradients sum to $\nabla W$. Arrange these strings in a prefix tree. At a prefix $u$, let $h(u)$ be the student's probability of matching one of the strings. A match has value one. A departure before a match has value zero. At each internal node, average the child values under the student's next-token probabilities. The root value is $W$. For $0<W<1$, draw the next token $v$ conditional on $E$ with probability
\[
p_\theta(v\mid x,H,u)\,\frac{h(uv)}{h(u)}.
\]
Using $1-h$ in the same formula samples $F$. After a match or departure, the student completes the answer as usual. The ratios telescope along each path, as in \cref{eq:scomplement}, giving the exact conditional laws. These conditional draws, $W$, and $\nabla W$ enter the same full estimator in \cref{eq:sfull}. The single string used in our experiments yields the first-departure sampler above.

\subsection{Conditional values and covariance credit}
\label{sec:app-conditional-values}
For every valid partition at fixed $H$,
\begin{align}
V&=WQ_E+(1-W)Q_F,\nonumber\\
\nabla V&=\Delta\nabla W+W\nabla Q_E+(1-W)\nabla Q_F.
\label{eq:sproduct}
\end{align}
For $S\in\{E,F\}$,
\begin{equation}
\nabla\log p_\theta(Y\mid x,H,S)
=s_Y-s_H-\nabla\log w_S.
\end{equation}
The conditional score has mean zero. Since $s_H$ and $\nabla\log w_S$ are fixed vectors within the region,
\begin{equation}
\nabla Q_S=\Cov_S(R,s_Y).
\label{eq:scov}
\end{equation}
For $n\ge2$ independent regional draws, write $\bar R=n^{-1}\sum_iR_i$. Independence across draws gives
\begin{align}
\E\sum_i(R_i-\bar R)s_i
&=n\E[Rs]-\frac1n\E\Bigl[\Bigl(\sum_jR_j\Bigr)\Bigl(\sum_i s_i\Bigr)\Bigr]\nonumber\\
&=(n-1)\{\E[Rs]-\E[R]\E[s]\}.
\end{align}
Thus
\begin{equation}
\widehat C_S=\frac1{n-1}\sum_i(R_i-\bar R)s_i
\end{equation}
is unbiased for \cref{eq:scov}. The same expression equals
\begin{equation}
\widehat C_S=\frac1n\sum_i
\left(R_i-\frac1{n-1}\sum_{j\ne i}R_j\right)s_i,
\end{equation}
which identifies the standard leave-one-out baseline within each branch. Using a denominator $n$ with the same sample mean would multiply the desired covariance by $(n-1)/n$.

\subsection{History baseline and full estimator}
\label{sec:history-estimator}
The baseline $b_x$ for each question is fixed before the current prefix. Hence
\begin{equation}
\E_H[b_xs_H]=b_x\nabla\sum_Hp_\theta(H\mid x)=0.
\label{eq:sbaseline}
\end{equation}
Its history may come from earlier policies; the baseline only needs to be determined before the current prefix is sampled. The regional sample means satisfy $\E\widehat Q_S=Q_S$. Combining \cref{eq:sproduct,eq:scov,eq:sbaseline} gives
\begin{align}
\widehat G_{\rm nat}={}&(\widehat V-b_x)s_H+\widehat\Delta\nabla W\nonumber\\
&+\sum_{S\in\{E,F\}}\frac{w_S}{n_S-1}
\sum_i(R_{Si}-\widehat Q_S)s_{Y_{Si}},\nonumber\\
\E\widehat G_{\rm nat}={}&\nabla J_x.
\label{eq:sfull}
\end{align}
The standard policy gradient covers prefixes with no accepted event. The cached baseline in \cref{eq:sbaseline} depends only on $x$ and its past visits.

Every valid $C$ partitions the same set of continuations, so the conditional estimator recovers the same $\nabla V(H)$ for each choice. The proposal rule can use the current student, $H$, and information from the teacher to choose $C$ before the continuations are sampled. The estimator takes the derivative at the chosen partition using only student probabilities.

\subsection{Surrogate loss and exact cancellation}
With masses, rewards, and baselines detached, define
\begin{align}
L_{\rm nat}={}&-\sg(W\widehat\Delta)\log p_\theta(HC\mid x)\nonumber\\
&-\sg(\widehat Q_F-b_x)\log p_\theta(H\mid x)\label{eq:ssurrogate}\\
&-\sum_{S,i}\sg\!\left[\frac{w_S(R_{Si}-\widehat Q_S)}{n_S-1}\right]
\log p_\theta(Y_{Si}\mid x).\nonumber
\end{align}
The first two prefix coefficients sum to $\widehat V-b_x$, and $W\widehat\Delta\nabla\log W=\widehat\Delta\nabla W$. Each regional coefficient sum is zero, canceling common prefix and normalization scores. Therefore $-\nabla L_{\rm nat}=\widehat G_{\rm nat}$ at the collection policy. This surrogate loss is used for a single update.

For two draws in region $S$, its residual is exactly
\begin{equation}
\frac{w_S}{2}(R_{S1}-R_{S2})(s_{Y_{S1}}-s_{Y_{S2}}).
\label{eq:sresidual}
\end{equation}
Equal rewards set both residual weights to zero, so neither full response needs a backward pass. For a given input, identical token sequences can be merged by summing their loss weights. Sequences with zero total weight can be omitted without changing the surrogate gradient. With independent Bernoulli rewards of success rate $Q_S$, two rows survive with probability $2Q_S(1-Q_S)$. Their expected count is $4Q_S(1-Q_S)$. Summing the two regions gives the formula for row counts in the main paper, bounded by two out of four collected answers. This concerns full-response residual rows, while the loss terms for $H$ and $HC$ and all collection work remain.

\subsection{What unbiased estimation requires}
\label{sec:app-unbiased-conditions}
For a simple prefix example, let $A\sim\mathrm{Bernoulli}(\sigma(\theta))$ be the first token decision and $R=A$, with every later token irrelevant to reward. All tails within a fixed prefix have the same reward. Every event difference and residual after that prefix therefore vanishes, yet
\begin{equation}
\nabla J=\sigma(\theta)(1-\sigma(\theta))>0.
\end{equation}
The credit for reaching the stopped prefix supplies this derivative. Removing it changes what the model learns even when the local event is sampled exactly.

If each region yields one correct and one incorrect answer, both observed means equal $1/2$ and the event credit is zero. The score differences in \cref{eq:sresidual} still give credit to the successful completion within each region.

\paragraph{What the complement tells the student.}
Outcomes in the complement show how well the student can answer when it takes another path. Consider two settings with the same question, student, prefix $H$ and proposal $C$, and with $Q_E=1/2$ in both. They differ only in the rewards in $F$. Every answer in $F$ fails in the first setting and succeeds in the second. Answers that begin with $C$, and their rewards, then have the same distribution in both settings. Yet the event credit $\rho\Delta$, with $\rho=W(1-W)$, is $\rho/2$ in the first setting and $-\rho/2$ in the second. A single answer from $F$ distinguishes the two settings and reveals the sign of the event credit. The same argument applies to any answer that a training rule never observes.

\begin{proposition}[Coverage for unbiased policy gradient estimation]
\label{prop:sobservable}
Suppose a training rule learns rewards only by scoring the full answers it draws. It may use the student's probabilities and scores and choose its draws adaptively. To estimate $\nabla J_x$ without bias for every binary reward function, the rule must have a positive probability of observing each answer $y$ with $p_\theta(y\mid x)>0$ and $\nabla p_\theta(y\mid x)\ne0$ under each such reward function.
\end{proposition}

\noindent\textit{Proof.}
Suppose the rule never draws such an answer $y$ under reward function $R$. Change only its reward to obtain $R'$. Each draw depends only on earlier draws and their rewards, so by induction the rule never draws $y$ under $R'$ either, and all its observations have the same distribution under $R$ and $R'$. The estimate therefore has the same mean under both reward functions, whereas
\[
\nabla J'_x-\nabla J_x=[R'(y)-R(y)]\,\nabla p_\theta(y\mid x)\ne0.
\tag*{\ensuremath{\square}}
\]

\method draws from both regions and samples from the student on fallback paths, so it can observe every answer with positive probability, and \cref{eq:sfull} shows that these observations suffice.

\subsection{Sample allocation and savings in gradient computation}
\label{app:samplecounts}
The covariance argument in \hyperref[sec:app-conditional-values]{Secs.~\ref*{sec:app-conditional-values}}--\ref{sec:history-estimator} permits any regional counts $n_E,n_F\ge2$ fixed before the conditional outcomes are observed. The counts can differ. With the corresponding $n_S-1$ normalization, the complete policy gradient estimator remains unbiased. If all answers at a fork receive the same reward, the estimator reduces to $(r-b_x)s_H$.

\begin{proposition}[Expected fraction of response rows skipped]
\label{prop:skipfraction}
At an accepted fork with independent binary rewards, the expected fraction of the $n_E+n_F$ residual rows for full responses removed by exactly zero coefficients, before duplicate merging, is
\begin{align}
&\frac{\sum_{S\in\{E,F\}}n_S[Q_S^{n_S}+(1-Q_S)^{n_S}]}{n_E+n_F}\nonumber\\
&\qquad{}\ge \frac{\sum_{S\in\{E,F\}}n_S2^{1-n_S}}{n_E+n_F}.
\label{eq:generalskip}
\end{align}
For equal counts $n_E=n_F=m$, the sharp lower bound is $2^{1-m}$. The implemented stratified sampling design therefore skips at least half of its four residual rows for full responses in expectation.
\end{proposition}

\noindent\textit{Proof.}
All residual coefficients in region $S$ vanish exactly when its sampled rewards agree. In a mixed binary group the sample mean is strictly between zero and one, so every coefficient is nonzero. Agreement has probability $Q_S^{n_S}+(1-Q_S)^{n_S}$ and removes all $n_S$ rows. Summing the expected omitted rows gives the expression. Convexity and symmetry give $Q_S^{n_S}+(1-Q_S)^{n_S}\ge2^{1-n_S}$, with equality at $Q_S=1/2$.\hfill$\square$

The bound is conditional on each accepted prefix, proposal and state before drawing the conditional answers. For equal counts of three or four per region, it becomes $1/4$ or $1/8$, respectively. Unbiased policy gradient estimation and exact cancellation for equal rewards continue to hold as the count changes. Savings in response tokens additionally depend on answer lengths. Credit from short sequences, fallback answers and collection are included in the complete execution account.

\subsection{Pairwise and pooled covariance estimators}
\label{app:pairedblocks}
For an even sample size in each branch, $m=2k$, choose $k$ disjoint pairs independently
of their outcomes. We can average the $k$ pairwise covariance estimates
or pool all $m$ answers.
In one region, with $s_i=s_{Y_i}$ and a perfect matching $M$, write
\begin{align*}
\widehat C_M
&=\frac1k\sum_{(i,j)\in M}\frac{(R_i-R_j)(s_i-s_j)}2,\\
\widehat C_{\rm pool}
&=\frac1{m-1}\sum_i(R_i-\bar R)s_i.
\end{align*}
Both estimate $\operatorname{Cov}(R,s\mid S)$ without bias.
For the prefix and event credits, use the mean reward over all samples in each branch.
The resulting complete policy gradient estimator is unbiased, and each pair's two
residual rows vanish when its rewards agree. For binary rewards, a row
is omitted with probability $Q_S^2+(1-Q_S)^2\ge1/2$, independently of $m$.

Pooling averages out the randomness of the pairing.
Let $\mathcal D_S$ denote the collected answers and their rewards and scores
in region $S$. Conditional on these answers, a uniform random perfect matching
includes each unordered pair with probability $1/(m-1)$. Therefore
\begin{align*}
\mathbb E_M[\widehat C_M\mid\mathcal D_S]
&=\frac1{m(m-1)}\sum_{i<j}(R_i-R_j)(s_i-s_j)\\
&=\widehat C_{\rm pool},
\end{align*}
where the last equality uses
$\sum_{i<j}(R_i-R_j)(s_i-s_j)=m\sum_i(R_i-\bar R)s_i$.
The prefix and event gradient terms do not depend on the matching, so the
same identity holds for the full policy gradient estimators, with
$\mathcal D=(\mathcal D_E,\mathcal D_F)$:
\[
\mathbb E_M[\widehat G_M\mid\mathcal D,H,C]
=\widehat G_{\rm pool}.
\]
The law of total covariance gives
\begin{align*}
&\operatorname{Cov}(\widehat G_M\mid H,C)
-\operatorname{Cov}(\widehat G_{\rm pool}\mid H,C)\\
&\qquad=\mathbb E\!\left[
\operatorname{Cov}_M(\widehat G_M\mid\mathcal D,H,C)
\mid H,C\right]\succeq0.
\end{align*}
Pooling is a Rao--Blackwellization over pairings and gives a gradient
covariance no larger than that of a random pairing. With binary rewards,
each pair cancels when its two rewards agree, saving at least half of the
full-response rows in expectation for every even $m$. Both estimators
give identical prefix and event credit on the same answers.

\section{Event Credit and Geometry}
\label{app:geometry}
\subsection{Precision of the event gradient estimate}
\label{sec:app-event-precision}
Fix $x,H,C$, $0<W<1$, and the two conditional continuation laws. Let only the log odds $z=\logit W$ of the event vary. Write $\bar W=1-W$, $\rho=W\bar W$, $Q_S=\E[R\mid H,S]$, $\sigma_S^2=\Var(R\mid H,S)$, and $\Delta=Q_E-Q_F$, as in the main text. The target is $g_z=\partial V/\partial z=\rho\Delta$. The result below permits any reward with finite second moments; the implementation uses binary rewards for final answers.

Let $e_i=\mathbf1_{\{Y_i\in E\}}$ indicate the region of an unstratified sample, and let $\bar R$ be the mean reward of the four unstratified answers. The event estimate from two answers per region and the leave-one-out estimate from four unstratified samples are
\begin{align}
\widehat g_{\rm split}&=\rho(\widehat Q_E-\widehat Q_F),\nonumber\\
\widehat g_{\rm LOO}&=\tfrac13\sum_{i=1}^{4}(R_i-\bar R)(e_i-W).
\end{align}
Both have mean $g_z$. Independent conditional draws give
\begin{equation}
\Var(\widehat g_{\rm split})=\tfrac{\rho^2}{2}(\sigma_E^2+\sigma_F^2).
\label{eq:svarb}
\end{equation}
For the leave-one-out estimate, put $V=WQ_E+\bar WQ_F$, $c=\rho\Delta$, and $\mu_{22}=\E[(R-V)^2(e-W)^2]$. Expanding its fourth-order sample sums yields
\begin{equation}
\Var(\widehat g_{\rm LOO})=\tfrac14\mu_{22}-\tfrac16c^2
+\tfrac1{12}\Var(R)\Var(e).
\end{equation}
Conditioning on the region gives
\begin{align}
\Var(e)&=\rho,\qquad \Var(R)=W\sigma_E^2+\bar W\sigma_F^2+\rho\Delta^2,\nonumber\\
\mu_{22}&=\rho(\bar W\sigma_E^2+W\sigma_F^2)+\rho(1-3\rho)\Delta^2.
\end{align}
Substitution proves
\begin{align}
\Var(\widehat g_{\rm LOO})=\frac{\rho}{12}\bigl[&(3-2W)\sigma_E^2+(1+2W)\sigma_F^2\nonumber\\
&{}+(3-10\rho)\Delta^2\bigr].
\label{eq:svarrloo}
\end{align}
Subtracting \cref{eq:svarb} from \cref{eq:svarrloo} gives
\begin{gather}
\Var(\widehat g_{\rm LOO})-\Var(\widehat g_{\rm split})
=\frac{\rho}{12}\bigl[c_E\sigma_E^2+c_F\sigma_F^2+c_\Delta\Delta^2\bigr],\nonumber\\
\begin{aligned}
c_E&=6(W-2/3)^2+1/3,\\
c_F&=6(W-1/3)^2+1/3,\\
c_\Delta&=10(W-1/2)^2+1/2.
\end{aligned}
\end{gather}
Every coefficient is positive. With four answers in both designs, the stratified estimate of event credit has strictly lower variance than the leave-one-out estimate whenever the reward varies across continuations of $H$. For a constant reward, both variances are zero.

\Needspace{6\baselineskip}
\paragraph{A uniform guarantee with four answers.}
Write $a_E=3-2W$, $a_F=1+2W$ and $a_\Delta=3-10\rho$ for the coefficients in \cref{eq:svarrloo}. Dividing \cref{eq:svarb} by \cref{eq:svarrloo} gives
\begin{align}
\frac{\Var(\widehat g_{\rm split})}{\Var(\widehat g_{\rm LOO})}
&=\frac{6\rho(\sigma_E^2+\sigma_F^2)}{a_E\sigma_E^2+a_F\sigma_F^2+a_\Delta\Delta^2}\nonumber\\
&\le\frac{6\rho}{\min(a_E,a_F)}\nonumber\\
&=\frac{6W(1-W)}{1+2\min(W,1-W)},
\label{eq:sfourbound}
\end{align}
because $a_E,a_F>0$ and $a_\Delta\ge1/2$. For $0<W\le1/2$ the bound equals $6W(1-W)/(1+2W)$. Its derivative $6(1-2W-2W^2)/(1+2W)^2$ vanishes at $W=(\sqrt3-1)/2$. By symmetry, the bound has two equal maxima, at $W=(\sqrt3-1)/2$ and $W=(3-\sqrt3)/2$, with value $6-3\sqrt3\approx0.804$. It equals $3/4$ at $W=1/2$ and tends to zero at both boundaries. Hence, at every $W$ and for every nonconstant reward with finite second moments, the split's estimate has at least $3\sqrt3-5\approx19.6\%$ lower variance than the leave-one-out estimate. \hyperref[fig:precision]{Fig.~\ref*{fig:precision}} of the main paper plots the reciprocal of the bound, which is at least $(2+\sqrt3)/3\approx1.24$. The constant is sharp. At $W=(\sqrt3-1)/2$, let the reward equal $1/2$ throughout $E$ and be a fair Bernoulli reward in $F$. Then $\Delta=0$ and $\sigma_E^2=0$, so the ratio equals the bound. Binary rewards approach the bound: for $W<1/2$, the success rates $Q_E=0$ and $Q_F=\epsilon$ give the ratio $6\rho(1-\epsilon)/[a_F(1-\epsilon)+a_\Delta\epsilon]$, which tends to the bound as $\epsilon\to0$. For $W>1/2$, exchange the roles of the regions. If the two regions have different constant rewards, the split's variance is zero while the leave-one-out variance is positive.

The allocation has a different effect on estimating the prefix value:
\begin{align}
\Var(\widehat V_{\rm split})&=\tfrac12(W^2\sigma_E^2+\bar W^2\sigma_F^2),\nonumber\\
\Var(\bar R_4)&=\tfrac14(W\sigma_E^2+\bar W\sigma_F^2+\rho\Delta^2).
\end{align}
Since $W^2\le W$ and $\bar W^2\le \bar W$, $\Var(\widehat V_{\rm split})\le2\Var(\bar R_4)$, with ratios approaching 2 near extreme masses and nondegenerate conditional rewards.

When the split explains at least half of the reward variance at a fixed prefix, the stratified prefix value estimator has no greater variance than the mean of four unstratified answers. The variance of the full policy gradient estimator also depends on the prefix and completion terms and the cross-covariances among all three terms. The result for the event coordinate (main paper, \hyperref[fig:precision]{Fig.~\ref*{fig:precision}}) and this trade in prefix value explain the allocation. The training comparison with unstratified sampling tests its total effect.

\begin{budgetproposition}[Balanced sampling is worst-case optimal]
\label{prop:minimax}
Fix a known $W$, with $\rho=W(1-W)>0$, and binary rewards. Each of $N$ queries, with $N$ even, returns an independent reward from a chosen region. The choice may depend on earlier rewards. Among estimates of $\rho\Delta$ that use only the queried regions and rewards and are unbiased for all branch success rates, the smallest worst-case variance is $\rho^2/N$. Drawing $N/2$ answers in each region attains it. For unstratified sampling, the smallest worst-case variance is $\rho/(4N)$.
\end{budgetproposition}
\noindent\textit{Proof.}
At $Q_E=Q_F=1/2$, the likelihood scores $L_E,L_F$ for these two rates are orthogonal martingale sums with $\E L_S^2=4\bar n_S$, where $\bar n_S$ is the expected number of queries to $S$ and $\bar n_E+\bar n_F=N$. Differentiating unbiasedness gives $\Cov(\widehat g,L_E)=\rho$ and $\Cov(\widehat g,L_F)=-\rho$. Projecting the centered estimate onto these orthogonal scores therefore gives
\begin{equation}
\Var(\widehat g)\ge\frac{\rho^2}{4}\left(\frac1{\bar n_E}+\frac1{\bar n_F}\right)\ge\frac{\rho^2}{N}.
\label{eq:sminimax}
\end{equation}
For even $N$, sampling each region $N/2$ times gives variance $2\rho^2[Q_E(1-Q_E)+Q_F(1-Q_F)]/N\le\rho^2/N$, with equality at $Q_E=Q_F=1/2$. Thus equal allocation attains the minimax variance $\rho^2/N$, even among designs whose allocation adapts to earlier rewards. Unstratified sampling instead has $\bar n_E=NW$ and $\bar n_F=N(1-W)$. At $Q_E=Q_F=1/2$, \cref{eq:sminimax} then gives variance at least $\rho/(4N)$. This bound is attained in the worst case by
\begin{equation}
\widehat g_{\rm ord}=\frac1N\sum_{i=1}^N(R_i-1/2)(e_i-W).
\label{eq:sminimaxordinary}
\end{equation}
Indeed, $\E\widehat g_{\rm ord}=\rho\Delta$, and $(R_i-1/2)^2=1/4$ gives $\Var(\widehat g_{\rm ord})=[\rho/4-\rho^2\Delta^2]/N\le\rho/(4N)$. Hence the optimal worst-case variance under unstratified sampling is exactly $1/(4\rho)$ times that under balanced sampling.\hfill$\square$

With four answers, the budget used in training, the split's estimate has lower variance than the leave-one-out estimate for every nonconstant reward distribution (\cref{eq:sfourbound}). At every even budget, \cref{prop:minimax} shows that equal allocation is optimal in the worst case over branch success rates.

\subsection{Local coordinates and shared parameters}
If conditional policies are fixed and $W=\sigma(z)$ is an independent event coordinate, $\partial V/\partial z=W(1-W)\Delta$. Varying $z$ changes how often the student writes the proposal, $W$, while keeping its success rate after the proposal, $Q_E$, fixed.

In the neural student, all three credit terms act through shared parameters. A positive event gap can coexist with a decrease in that event's probability after the complete policy gradient update. For a finite exact example, let $p=\sigma(\theta)$. Prefix $H_1$ has probability $p$ and always succeeds. Prefix $H_0$ has probability $1-p$, and succeeds only in an event whose conditional mass is $W_0=1-p$. Then
\begin{equation}
J=p+(1-p)^2,\quad
\nabla_\theta J=p(1-p)(2p-1).
\end{equation}
The gap at $H_0$ is $\Delta_0=1$. At $p=0.8$, the prefix contributes $0.128$ to the derivative. The event contributes $-0.032$ because increasing $p$ lowers $W_0=1-p$.

At $H_0$, only answers that begin with the proposal succeed, so the event term alone would lower $\theta$ and make the proposal more likely. The prefix term favors reaching $H_1$, where every answer succeeds, and outweighs the event term four to one. The resulting gradient is $\nabla_\theta J=0.096$, so a sufficiently small ascent step raises expected reward even as $W_0$ falls. Even a useful teacher proposal can become less likely, because the full gradient favors an earlier path that leads to better results. This illustrates why \method can give credit to a useful teacher proposal while still favoring a better reasoning path chosen before the fork.

\subsection{A matching decomposition of reward and probability geometry}
\label{sec:app-reward-geometry}
The same event partition separates task variation:
\begin{align}
\Var(R\mid H)={}&W\Var(R\mid H,E)\nonumber\\
&+(1-W)\Var(R\mid H,F)\nonumber\\
&+W(1-W)\Delta^2.
\label{eq:srewardvariance}
\end{align}
The first two terms measure the expected within-branch reward variance; the final term measures variation between branches. Define the explained reward variance $\mathcal B=W(1-W)\Delta^2$. For the centered region indicator $U=\mathbf1_E-W$, $\Var(U)=W(1-W)$ and $\E[(R-V)U]=W(1-W)\Delta$. The least-squares projection of centered reward onto the span of $U$ is $\Delta U$, with squared norm $\mathcal B$. Let the log odds $z$ of the mixture weight vary independently, holding conditional policies fixed. The score is then $U$ and the Fisher information is $\mathcal I_z=W(1-W)$. Hence
\begin{equation}
\|\Pi_{\operatorname{span}(U)}(R-V)\|_2^2
=\mathcal B
=\frac{(\partial V/\partial z)^2}{\mathcal I_z}.
\label{eq:sprojection}
\end{equation}
The reward variation explained by region identity thus equals the squared event credit normalized by its probability geometry. For binary reward, the remaining conditional variance, weighted by the student's region probabilities, is $V(1-V)-\mathcal B$. This motivates measuring both signed event credit and explained reward variance when selecting future events.

\paragraph{Value per unit of distributional change.}
The same quantity gives the local value of moving the student's probability mass across the event boundary. Let $\mu_E,\mu_F$ be the two conditional continuation laws at $H$, $p_w=w\mu_E+(1-w)\mu_F$, and $V(w)=wQ_E+(1-w)Q_F$.
\begin{proposition}[Local value of the event direction]
\label{prop:skl}
Fix $W\in(0,1)$ and the two conditional laws. As $\epsilon\downarrow0$,
\begin{equation*}
\sup_{w:\,D_{\rm KL}(p_w\Vert p_W)\le\epsilon}\bigl[V(w)-V(W)\bigr]
=\sqrt{2\epsilon\mathcal B}+O_W(|\Delta|\epsilon).
\end{equation*}
The same leading term holds with the KL direction reversed.
\end{proposition}
\noindent\textit{Proof.}
The supports of $\mu_E$ and $\mu_F$ are disjoint, so $D_{\rm KL}(p_w\Vert p_W)$ equals the Bernoulli divergence
\[
D_{\rm KL}(\operatorname{Bern}(w)\Vert\operatorname{Bern}(W))=\frac{\delta^2}{2W(1-W)}+O_W(|\delta|^3)
\]
for $\delta=w-W$, while $V(w)-V(W)=\delta\Delta$ exactly. If $\Delta=0$, $V(w)$ is constant and the gain is exactly zero. Otherwise, the maximizing displacement has the sign of $\Delta$ and magnitude $\sqrt{2W(1-W)\epsilon}+O_W(\epsilon)$, which gives the result. Reversing the KL preserves the quadratic term.\hfill$\square$

\noindent \Cref{prop:skl} takes $\epsilon\to0$ at a fixed interior mass. For masses approaching 0 or 1, the joint limit requires $\epsilon/\min(W,1-W)\to0$.

\paragraph{The share of locally available improvement.}
At the same fixed prefix, let $\mathcal G_{\rm all}(\epsilon)$ denote the largest
reward gain over laws on the same finite continuation support within KL
divergence $\epsilon$ of the current law, and let $\mathcal G_{\rm event}(\epsilon)$ restrict that change
to the event mass with both regional laws fixed.
For $0<V<1$ and binary reward, the KL chain rule across the success set
$\{R=1\}$ gives
\begin{align*}
D_{\rm KL}(q\Vert p_W)
&\ge D_{\rm KL}(\operatorname{Bern}(\E_qR)
\,\Vert\,{\operatorname{Bern}}(V)).
\end{align*}
Equality holds when the conditional laws within the success and failure
sets are unchanged. Applying the preceding Bernoulli expansion at $V$
therefore gives
\[
\mathcal G_{\rm all}(\epsilon)
=\sqrt{2\epsilon\Var(R\mid H)}+O_V(\epsilon).
\]
Consequently,
\begin{align*}
\lim_{\epsilon\downarrow0}
\left(\frac{\mathcal G_{\rm event}(\epsilon)}{\mathcal G_{\rm all}(\epsilon)}\right)^2
&=\frac{\mathcal B}{\Var(R\mid H)}\\
&=\operatorname{Corr}(R,\mathbf1_E\mid H)^2.
\end{align*}
Thus the fraction of variance explained is the squared share of locally
available value gain captured by reweighting the two regions, or the
squared cosine between their centered indicator and centered reward.
If the reward is constant over every continuation within each region and $\Var(R\mid H)>0$, this share is one. One region is then exactly the success set. Reweighting the two regions preserves the conditional laws within the success and failure sets and attains equality in the KL chain rule above. Consequently, for every $\epsilon\ge0$,
\begin{equation}
\mathcal G_{\rm event}(\epsilon)=\mathcal G_{\rm all}(\epsilon)
=\max_{q:\,\operatorname{kl}(q\Vert V)\le\epsilon}(q-V),
\label{eq:spurefinite}
\end{equation}
where $\operatorname{kl}$ denotes Bernoulli KL divergence and $q\in[0,1]$. The gain reaches $1-V$ once $\epsilon\ge-\log V$. Constant rewards within each region also make every sampled regional mean exact and every residual coefficient zero. With the input, history, prefix and proposal fixed, the estimator equals $(V-b_x)s_H+\Delta\nabla W$ on every draw. In an individual training fork, agreement between the two observed rewards in a region already suffices to skip both full-response rows from that region.
When the reward variance is zero, every supported continuation has the
same reward: both gains and $\mathcal B$ are zero, and the ratio is left
undefined. These are statements about continuation distributions at a
fixed prefix. An update to shared parameters also changes the prefix distribution and both conditional laws. Here $\mathcal B$ quantifies the value available when only the event mass varies. The complete parameter update combines all three types of credit.

For a tail score $t=\nabla\log p_\theta(Z\mid x,H)$, its conditional means are $\E[t\mid E]=\nabla W/W$ and $\E[t\mid F]=-\nabla W/(1-W)$. Therefore the conditional Fisher information is
\begin{align}
\mathcal I_H&=\E[tt^\top\mid H]=\frac{\nabla W\,\nabla W^\top}{W(1-W)}\nonumber\\
&\quad{}+W\Cov(t\mid E)+(1-W)\Cov(t\mid F).
\label{eq:sfisher}
\end{align}
\looseness=-1\relax The first component is the probability geometry of changing event mass, and the others describe variation inside the conditional policies. The variance decomposition shows where rewards vary, and the Fisher decomposition shows how probability can move. Both separate a choice component from completion components, matching the event credit and the completion credit within each region. The expected number of physical residual rows weights both sampled regions equally, $4[Q_E(1-Q_E)+Q_F(1-Q_F)]$; it differs from the activity weighted by the student's region probabilities, $4[V(1-V)-\mathcal B]$. Physical replay depends on the unweighted regional variances and sequence lengths. We measure row counts, token lengths and complete times directly.

\subsection{Measuring consequences with independent pairs}
\label{app:pairs}
With $d_1=R_{E1}-R_{F1}$ and $d_2=R_{E2}-R_{F2}$, the pairs are independent conditional on the current $H,C$, student state, and history before sampling. Hence
\begin{equation}
\E[d_1d_2\mid H,C]=\E[d_1]\E[d_2]=\Delta^2,
\end{equation}
so $\rho\,d_1d_2$ estimates the explained reward variation $\mathcal B=\rho\Delta^2$ without bias, with $\rho=W(1-W)$. Since $\widehat\Delta=(d_1+d_2)/2$, direct expansion gives
\begin{equation}
\widehat\Delta^2-d_1d_2=(d_1-d_2)^2/4.
\end{equation}

\paragraph{A symmetrized estimator.}
The two answers in each branch are interchangeable. Averaging $\rho\,d_1d_2$ over the two possible pairings gives
\begin{align}
\widehat{\mathcal B}_{\rm sym}&=\rho\Big(\widehat\Delta^2-\frac{N_{\rm long}}{8}\Big),\nonumber\\
N_{\rm long}&=2\sum_{S\in\{E,F\}}(R_{S1}-R_{S2})^2.
\label{eq:ssym}
\end{align}
With binary rewards, $N_{\rm long}$ is the number of full-response rows with nonzero residual coefficients before merging (\cref{eq:sresidual}). Scaled by $1/8$, the same quantity estimates the sampling variance of the estimated reward gap without bias. Since $\E[(R_{S1}-R_{S2})^2]=2\sigma_S^2$,
\begin{equation}
\E\Big[\frac{N_{\rm long}}8\,\Big|\,H,C\Big]
=\frac{\sigma_E^2+\sigma_F^2}{2}
=\Var(\widehat\Delta\mid H,C).
\label{eq:srownoise}
\end{equation}
Because $\E[\widehat\Delta^2]=\Delta^2+\Var(\widehat\Delta)$, subtracting this estimate of sampling variance gives an unbiased estimate of $\mathcal B$.

\begin{proposition}[Estimating explained reward variation from four answers]
\label{prop:sbestB}
Fix $0<W<1$ and draw two independent binary rewards from each region, independently across regions. Among estimates computed from the four rewards that are unbiased for $\mathcal B$ at every pair $(Q_E,Q_F)$, $\widehat{\mathcal B}_{\rm sym}$ has the smallest variance at every pair. Averaging the pairings reduces the variance of $\rho\,d_1d_2$ by $\rho^2\sigma_E^2\sigma_F^2$. If the number of answers in each region is fixed before sampling and either region receives only one answer, no estimate is unbiased for $\mathcal B$ at every pair.
\end{proposition}

\noindent\textit{Proof.}
The success counts $K_S=R_{S1}+R_{S2}\sim\mathrm{Bin}(2,Q_S)$ are independent and sufficient, since the order of successes within a region is uniform given $K_S$. Their joint law is complete. If $\E\,g(K_E,K_F)=0$ for all rates, then $\sum_{a,b}g(a,b)\beta_a(Q_E)\beta_b(Q_F)\equiv0$ for the quadratic Bernstein polynomials $\beta_0,\beta_1,\beta_2$, and the linear independence of their products forces $g\equiv0$. Now $\widehat\Delta=(K_E-K_F)/2$, and $N_{\rm long}/2$ counts the regions with $K_S=1$. Hence $\widehat{\mathcal B}_{\rm sym}$ is an unbiased function of the complete sufficient statistic, and the Lehmann--Scheff\'e theorem gives the first claim. Swapping the two answers within a region exchanges the two pairings, so $\widehat{\mathcal B}_{\rm sym}=\E[\rho\,d_1d_2\mid K_E,K_F]$. The difference
\[
\rho\,d_1d_2-\widehat{\mathcal B}_{\rm sym}
=\tfrac{\rho}{2}(R_{E1}-R_{E2})(R_{F1}-R_{F2})
\]
has second moment $\rho^2\sigma_E^2\sigma_F^2$ because the regions are independent. Finally, with one binary answer in region $S$, every estimate has an expectation affine in $Q_S$, whereas $\mathcal B=\rho(Q_E-Q_F)^2$ has second derivative $2\rho>0$ in $Q_S$.\nobreak\hfill$\square$

Two answers per region are therefore the smallest fixed allocation that can measure, without bias, how strongly a fork separates outcomes. This requirement is specific to the squared gap in $\mathcal B$. The signed credit $\rho\Delta$ is affine in each rate and can be estimated without bias from one answer per region. The second answer in each region supplies the within-region comparison needed for exact cancellation in \cref{eq:sresidual}.

Both estimates of $\mathcal B$ can be negative on individual forks, and we keep their signs so that averages stay unbiased. By \cref{eq:srownoise}, the row counts behind \hyperref[tab:replay]{Table~\ref*{tab:replay}} of the main paper also measure sampling noise. Across accepted forks, the mean of $N_{\rm long}/8$ is approximately $0.065$ on Geometry3K and $0.098$ on MMK12. These values estimate the average of $\Var(\widehat\Delta\mid H,C)$, which is at most $1/4$ with binary rewards. Thus the same four answers give the direction of credit, an estimate of how much reward variation the fork explains, and the number of full responses needed for backpropagation.

\begin{figure}[t]
\centering
\includegraphics[width=\linewidth]{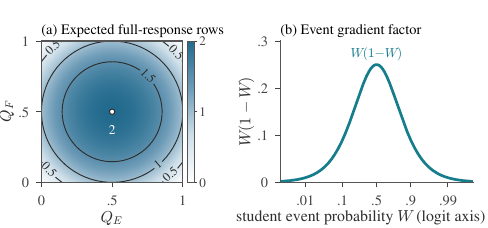}
\caption{\textbf{Two exact consequences of the policy gradient decomposition.} (a)~With two independent binary rewards per region, a region contributes both full-response rows exactly when its rewards differ. The map shows the expected number of the four rows replayed before identical rows are merged, $4[Q_E(1-Q_E)+Q_F(1-Q_F)]$. It is zero at the corners and reaches two at $Q_E=Q_F=1/2$. (b)~With both conditional laws fixed, the event credit is $\partial V/\partial z=W(1-W)\Delta$. The plotted factor $W(1-W)$ peaks at $W=1/2$ and tends to zero as $W$ approaches either~endpoint.}
\label{fig:stheory}
\end{figure}

\subsection{History as a control variate}
For an unbiased vector estimator $G_0$ and zero-mean prefix score $s_H$, the family $G_b=G_0-b s_H$ has the same mean. Its Euclidean second moment is minimized, when the denominator is nonzero, by
\begin{equation}
b^*=\frac{\E\langle G_0,s_H\rangle}{\E\|s_H\|^2}.
\end{equation}
The optimum depends on the expected inner product of the gradient estimate and the prefix score. We use the historical reward mean as an inexpensive reference available before sampling. On saved training batches, the paired difference of squared norms $\|G_b\|^2-\|G_0\|^2$ measures the effect of subtracting the actual history term. When the conditional means agree, its expectation equals the difference between the traces of the two covariances. This diagnostic measures variance behavior along the observed trajectory.

\section{Comparison and Reproducibility Protocol}
\label{app:protocol}
\subsection{Datasets, models, and experimental settings}
For Geometry3K, we use all 2,101 training questions and 601 ID evaluation questions~\cite{lu2021intergps}. For MMK12, we use the fixed public \texttt{xyliu6/k12-freeform} \texttt{mini\_train}~subset~\cite{meng2025mmeureka}. For OOD evaluation, we use five held-out benchmarks listed in \cref{tab:datasets}. Training inputs contain the complete original question and all images. Only the teacher receives the additional premises. Transparent MMK12 images are rendered on a white background.

\paragraph{Offline premises.}
The premises were prepared before training and are reused unchanged. We prepared premise annotations for all 2,101 Geometry3K and 2,100 MMK12 training questions using \texttt{gpt-5.6-sol}. \method retains only facts tagged as directly supported by the question text, the image, or both. We applied mathematical consistency checks to all generated annotations. We also manually reviewed and annotated a subset of ambiguous cases.

All methods use Qwen2.5-VL-7B-Instruct~\cite{bai2025qwen25vl} as their base model. In \method, this model with its adapters disabled serves as the frozen teacher and proposes steps from the reviewed premises. The common adapter specification targets seven linear projections in each of 28 language layers and two linear layers in the vision-language merger: 198 modules and 40,673,280 FP32 trainable parameters. The adapters use rank 16, $\alpha=32$, and zero dropout. The frozen model backbone uses BF16; the frozen output head produces FP32 logits. \method uses AdamW with an initial learning rate of $10^{-5}$, betas $(0.9,0.999)$, epsilon $10^{-8}$ and no warmup. 

\noindent SFT, SFT+RLOO, RLOO~\cite{ahmadian2024rloo}, GRPO~\cite{shao2024deepseekmath}, DAPO~\cite{yu2025dapo}, OPSD~\cite{zhao2026opsd} and UFT~\cite{liu2025uft} use the same training hyperparameters, initialization and randomization settings as \method. For NoisyRollout~\cite{liu2025noisyrollout}, VGPO~\cite{wang2026vgpo}, MBPO, and PIVOT~\cite{song2026pivot}, we follow the optimizer and training settings documented by the original authors. Following the rollout comparison in NoisyRollout~\cite{liu2025noisyrollout}, we generate four responses per question with both NoisyRollout and VGPO to match the four answers sampled at each accepted \method fork.

Each training batch contains at most 32 original questions; the final batches contain 21 Geometry3K or 20 MMK12 questions. All questions contribute, including the final partial batch. During training, we constrain the number of pixels per image to 3,136\nobreak\hbox{--}401,408, with at most 512 visual tokens per image. Public prompts have protection up to 6,144 tokens; responses are capped at 2,048 and total context at 8,192. Overlong input is an explicit error. The shared system prompt requests \texttt{<think>} reasoning and a boxed final answer.

\begin{table}[t]
\centering\small
\caption{\textbf{Fixed held-out transfer benchmarks.} MathVerse includes Text Dominant, Text Lite, Vision Intensive, Vision Dominant, and Vision Only, with 788 items each. It excludes Text Only.}
\label{tab:datasets}
\setlength{\tabcolsep}{1.8pt}
\begin{tabular*}{\linewidth}{@{\extracolsep{\fill}}lrl@{}}
\toprule
Benchmark&Items&Evaluation unit\\
\midrule
MathVerse&3,940&Five visual variants of 788 problems\\
MathVista&1,000&Fixed testmini manifest\\
MATH-Vision&3,040&Fixed complete test manifest\\
We-Math&1,740&Individual questions\\
HallusionBench&951&Individual yes/no questions\\
\midrule
Total&10,671&Unweighted Mean over five benchmarks\\
\bottomrule
\end{tabular*}
\end{table}

At evaluation, images are preprocessed to the adopted 262,144--1,000,000-pixel range before the original processor, without the training 512-token image cap. Every method receives the original question and image, greedy decoding, response cap 2,048, and repetition penalty 1. Only the initial model is used for Base.

\subsection{Evaluation rules}
All methods and ablations use the same ID and OOD evaluation rules. We use MathRuler to score final answers during training and ID evaluation. Using the official NoisyRollout codebase~\cite{liu2025noisyrollout}, we score HallusionBench by answer matching. We remove empty \texttt{\textbackslash boxed\{\}} entries and use a fixed version of the MathRuler extractor to read the last boxed answer. We convert that answer to lowercase and compare it with the reference label. 

To assess whether the transfer gains persist when HallusionBench is excluded, \cref{sec:stratified-comparison} compares mean accuracy across MathVerse, MathVista, MathVision, and WeMath for SFT, SFT+RLOO, RLOO, and \method with and without stratified sampling.

\subsection{Training cost}
\hyperref[tab:main]{Table~\ref*{tab:main}} of the main paper reports GPU hours for each full training run on eight H20 GPUs.\par
\begingroup\interlinepenalty=10000\relax\noindent \hyperref[fig:cost]{Figure~\ref*{fig:cost}} plots ID accuracy against the cumulative training GPU hours at each checkpoint.\par\endgroup

\section{Additional Comparisons and Analyses}
\label{app:results}
\raggedbottom
\subsection[Comparing sampling under the same objective]{\raggedright Comparing sampling under the \mbox{same objective}}
\label{sec:stratified-comparison}
The control with unstratified sampling uses the same causal prefix rule, proposal acceptance, and fallback policy as \method. After an accepted prefix $H$, it draws four independent unstratified samples without a split.
\par\noindent Its policy gradient estimator is
\begin{equation}
\widehat G_{4}=(\bar R-b_x)s_H+
\frac13\sum_{i=1}^{4}(R_i-\bar R)s_{Y_i}.
\end{equation}
\begingroup\clubpenalty=10000\relax Both $\widehat G_4$ and the \method estimator have the same mean policy gradient. The training variants use the same prefix and eligibility rules. Each student samples its own prefixes as it learns.\par\endgroup

\begin{table}[!htbp]
\centering
\caption{\textbf{Transfer to four visual math benchmarks.} Final-answer accuracy (\%) by training set. The mean excludes HallusionBench and weights the four unrounded accuracies equally. \hyperref[tab:ablation]{Table~\ref*{tab:ablation}} of the main paper defines both ablations.}
\label{tab:svisualmath}

\begingroup
\small
\setlength{\tabcolsep}{0pt}
\begin{tabular*}{\linewidth}{@{}l@{\extracolsep{\fill}}ccccc@{}}
\toprule
Method & \shortstack{Math\\Verse} & \shortstack{Math\\Vista} & \shortstack{Math\\Vision} & WeMath & Mean\\
\midrule
\multicolumn{6}{c}{\emph{Trained on Geometry3K}}\\
\addlinespace[1pt]
SFT & 40.23 & 60.70 & 20.59 & 48.10 & 42.41\\
SFT+RLOO & 47.56 & 66.80 & 24.70 & 61.44 & 50.13\\
RLOO & 49.70 & 68.00 & 26.32 & 66.15 & 52.54\\
\addlinespace[2pt]
Unstratified & 48.98 & 67.20 & 26.35 & 63.91 & 51.61\\
No additional premises & \textbf{50.86} & 68.80 & \textbf{28.39} & 63.51 & 52.89\\
\method{} & 50.61 & \textbf{71.40} & 28.16 & \textbf{68.79} & \textbf{54.74}\\
\midrule
\multicolumn{6}{c}{\emph{Trained on MMK12}}\\
\addlinespace[1pt]
SFT & 43.30 & 63.30 & 21.97 & 50.75 & 44.83\\
SFT+RLOO & 49.44 & 70.40 & 24.93 & 63.05 & 51.96\\
RLOO & 50.96 & 70.90 & 27.14 & 65.69 & 53.67\\
\addlinespace[2pt]
Unstratified & 51.52 & 68.40 & 27.40 & 66.84 & 53.54\\
No additional premises & 50.48 & 70.10 & 27.93 & 63.10 & 52.90\\
\method{} & \textbf{53.50} & \textbf{71.30} & \textbf{29.38} & \textbf{69.08} & \textbf{55.81}\\
\bottomrule
\end{tabular*}
\endgroup

\end{table}

\paragraph{Transfer to new visual math problems.}
We give MathVerse, MathVista, MathVision, and WeMath equal weight (\cref{tab:svisualmath}). We consider HallusionBench separately because scoring requires a boxed yes/no answer. With either training source, SFT+RLOO improves on SFT on all four benchmarks. RLOO leads SFT+RLOO on each, by 2.41 points on average after Geometry3K training and 1.72 after MMK12 training.

The sampling ablation fixes the prefix, proposal, and fallback rules. Replacing four unstratified answers with two per branch raises mean accuracy from 51.61\% to 54.74\% after Geometry3K training and from 53.54\% to 55.81\% after MMK12 training. The control trails RLOO on average, and \method outperforms the control and RLOO on every math benchmark. These results suggest that comparing alternative reasoning choices during training can improve generalization to new problems, even with the same rollout budget and learning objective.

\onecolumn

\raggedbottom

\begin{multicols}{2}
\raggedcolumns
\ifdefined\leftlinenumbers\leftlinenumbers\fi

\paragraph{Paired evaluation against baselines.}
We matched predictions by question ID and computed gains from unrounded accuracies (\cref{tab:sbootstrap-baselines}). On benchmark $d$, $n_d^+$ questions are answered correctly only by \method and $n_d^-$ only by the comparison method. With $n_d$ questions in total, the benchmark gain and the equally weighted mean across the five OOD benchmarks, both in percentage points, are
\[
g_d=100\,\frac{n_d^+-n_d^-}{n_d},
\qquad
\bar g_{\mathrm{OOD}}=\frac{1}{5}\sum_{d=1}^{5}g_d .
\]
We recomputed the gains in 10,000 paired cluster bootstrap resamples, keeping the five visual versions of each MathVerse problem together (788 families). All four 95\% intervals for mean OOD gain lie above zero for both training sources. GRPO and RLOO already train students on rewards for their own answers. Guiding exploration with \method yields a further 1.79 to 2.02 points over these baselines on new questions.

\paragraph{Do the teacher's premises help beyond visual math?}
In the \emph{No additional premises} ablation (\cref{tab:svisualmath}), the teacher sees only the image, question, and student prefix. The \method teacher also sees reviewed visual facts. Both variants draw two answers per branch. The premises guide which step those answers test. At a fixed student policy, the gradient estimate has the same expectation for every valid proposal.

\columnbreak
\ifdefined\rightlinenumbers\rightlinenumbers\fi

Providing these premises raises mean accuracy on the four visual math benchmarks by 1.85 points after Geometry3K training and 2.91 after MMK12 training. On HallusionBench, students independently answer yes/no questions about new images. \method scores 3.05 points higher than the variant without additional premises for either training source.

\paragraph{Variance and mean squared error evaluation.}
\hyperref[fig:event-gradient-variance]{Figures~\ref*{fig:event-gradient-variance}} and~\ref{fig:event-credit-error} of the main paper use frozen \method students and a fixed set of 64 randomly selected training questions per source, with three repetitions per question. The Geometry3K training set has a substantial imbalance in problem types: 1,034 length, 816 angle, 200 area, and 51 ratio problems. For Geometry3K, we therefore use stratified random sampling to select our questions so as to preserve the original distribution of problem types and reduce sampling variability. In \hyperref[fig:event-credit-error]{Fig.~\ref*{fig:event-credit-error}}, the reference for each repetition is the average event credit from the other two repetitions of stratified sampling at the same prefix and proposal.

On these evaluation questions, \method's stratified sampling reduces both event gradient variance and the mean squared error of event credit estimates on MMK12 and Geometry3K.\par

\end{multicols}

\par\medskip
\begingroup\ifdefined\nolinenumbers\nolinenumbers\fi
\noindent\begin{minipage}{\linewidth}
\centering
\captionof{table}{\textbf{Paired bootstrap comparison with baselines.} Each gain is \method's accuracy minus the baseline's, in percentage points. Brackets give 95\% confidence intervals from 10,000 paired bootstrap resamples of question families, with question counts that can vary across resamples. Mean OOD weights all five benchmarks equally.}
\label{tab:sbootstrap-baselines}

\begingroup
\normalsize
\setlength{\tabcolsep}{0pt}
\renewcommand{\arraystretch}{1.20}
\begin{tabular*}{.90\linewidth}{
  @{}w{l}{.17\linewidth}w{l}{.215\linewidth}
  @{\extracolsep{\fill}\enspace}w{r}{3em}
  @{\extracolsep{0pt}\enspace}w{r}{3.5em}@{\,}w{l}{3.3em}
  @{\extracolsep{\fill}\quad}w{r}{3em}
  @{\extracolsep{0pt}\enspace}w{r}{3.5em}@{\,}w{l}{3.3em}@{}}
\toprule
& & \multicolumn{3}{c}{ID accuracy} & \multicolumn{3}{c}{Mean OOD accuracy}\\
\cmidrule(lr){3-5}\cmidrule(l){6-8}
Training set & Baseline & Gain & \multicolumn{2}{c}{95\% CI} & Gain & \multicolumn{2}{c}{95\% CI}\\
\midrule
\multirow{4}{*}{Geometry3K} & Base & +9.65 & [+5.96, & +13.41] & +4.43 & [+3.43, & +5.40]\\
 & SFT & +9.98 & [+5.83, & +14.06] & +10.73 & [+9.54, & +11.91]\\
 & GRPO & +2.33 & [\textminus0.22, & +4.97] & +2.02 & [+1.14, & +2.90]\\
 & RLOO & +3.66 & [+0.35, & +7.02] & +1.95 & [+1.05, & +2.85]\\
\cmidrule{1-8}
\multirow{4}{*}{MMK12} & Base & +15.59 & [+12.15, & +19.07] & +5.39 & [+4.32, & +6.44]\\
 & SFT & +23.76 & [+19.80, & +27.84] & +9.15 & [+7.94, & +10.32]\\
 & GRPO & +3.84 & [+0.62, & +6.92] & +1.79 & [+0.85, & +2.74]\\
 & RLOO & +4.08 & [+0.98, & +7.16] & +1.88 & [+0.94, & +2.80]\\
\bottomrule
\end{tabular*}
\endgroup

\end{minipage}\par\endgroup
\medskip

\Needspace{13\baselineskip}

\begin{multicols}{2}
\raggedcolumns
\ifdefined\leftlinenumbers\leftlinenumbers\fi

\par\medskip
\begingroup\ifdefined\nolinenumbers\nolinenumbers\fi
\noindent\begin{minipage}{\linewidth}
\centering
\captionof{table}{\textbf{Solving a MathVerse angle problem under two wordings.} Accuracy (\%) on the selected Vision Dominant problems. \emph{Original} uses the original question; \emph{Angle value stated in text} adds a marked angle's measure, verified in an official text version. \emph{Correct in both} is the percentage solved under both wordings. \emph{No additional premises} keeps stratified sampling. Its teacher sees only the image, question and student prefix.}
\label{tab:sanglepanel}

\begingroup
\small
\setlength{\tabcolsep}{1.8pt}
\begin{tabular*}{\linewidth}{@{\extracolsep{\fill}}llrrr@{}}
\toprule
Training set & Training variant & Original & \shortstack[r]{Angle value\\stated in text} & \shortstack[r]{Correct\\in both}\\
\midrule
--- & Base & 60.66 & 57.38 & 44.26\\
\midrule
\multirow{2}{*}{Geometry3K} & \parbox[c]{5.8em}{\raggedright No additional\\premises} & 63.93 & 59.02 & 47.54\\
\addlinespace[1.5pt]
 & \method & \textbf{75.41} & \textbf{75.41} & \textbf{63.93}\\
\midrule
\multirow{2}{*}{MMK12} & \parbox[c]{5.8em}{\raggedright No additional\\premises} & 73.77 & 75.41 & 63.93\\
\addlinespace[1.5pt]
 & \method & \textbf{81.97} & \textbf{91.80} & \textbf{80.33}\\
\bottomrule
\end{tabular*}
\endgroup

\end{minipage}\par\endgroup
\medskip

\paragraph{From Visual Facts to Relational Reasoning.}
Can the student use one marked angle to find another? We selected MathVerse Vision Dominant problems where the marked angle differs in measure from the target and verified each marked value against an official text version of that problem. We added the marked value to each question, keeping the diagram and answer choices fixed. Let $D$ be the set of problems a student solves under the original wording and $T$ the set it solves when the marked value is also stated. For $N$ paired problems, the first two accuracy columns in \cref{tab:sanglepanel} report $100|D|/N$ and $100|T|/N$. The last column gives $100|D\cap T|/N$, the percentage of problems solved under both wordings.\par
\columnbreak
\ifdefined\rightlinenumbers\rightlinenumbers\fi

For each training source, \method leads the variant without additional premises by 16.4 percentage points on both \emph{Angle value stated in text} and \emph{Correct in both} (\cref{tab:sanglepanel}). In the parallel-lines example, both questions ask for angle~2. The original shows angle~1 as $50^\circ$ only in the diagram. The second adds ``Angle~1 is $50^\circ$.'' The student must still infer how the two angles are related. On the original question, both Geometry3K students answered $130^\circ$. Under the second wording, the variant without additional premises treated angles~1 and~2 as corresponding and switched to $50^\circ$. \method used the supplementary relationship to recover $180^\circ-50^\circ=130^\circ$. A training fork can compare the two choices using final rewards.

\paragraph{Contributions of sampling and teacher premises.}
\Cref{tab:sbootstrap-ablations} gives the paired results for the ablations in \hyperref[tab:ablation]{Table~\ref*{tab:ablation}} of the main paper. With four answers per accepted prefix and the same proposal rules, stratified sampling raises mean OOD accuracy by 2.99 points after Geometry3K training and 2.74 after MMK12 training. With two answers per branch, giving the teacher visual premises adds 2.09 and 2.94 points, respectively. All four OOD intervals start at $+1.17$ points or higher.

For both training sources, \method leads GRPO and RLOO in mean OOD accuracy (\cref{tab:sbootstrap-baselines}). The teacher uses visual premises to suggest a step. The student tries the step in two answers and starts two others differently. The proposal earns positive credit if the first pair produces more correct answers and negative credit if the second pair does.

\end{multicols}

\par\medskip
\begingroup\ifdefined\nolinenumbers\nolinenumbers\fi
\noindent\begin{minipage}{\linewidth}
\centering
\captionof{table}{\textbf{Paired bootstrap comparison with ablated variants.} \method's gains over the variants in \hyperref[tab:ablation]{Table~\ref*{tab:ablation}} of the main paper are reported in percentage points. Brackets give 95\% confidence intervals from 10,000 paired bootstrap resamples of question families, with question counts that can vary across resamples.}
\label{tab:sbootstrap-ablations}

\begingroup
\normalsize
\setlength{\tabcolsep}{0pt}
\renewcommand{\arraystretch}{1.20}
\begin{tabular*}{.90\linewidth}{
  @{}w{l}{.17\linewidth}w{l}{.215\linewidth}
  @{\extracolsep{\fill}\enspace}w{r}{3em}
  @{\extracolsep{0pt}\enspace}w{r}{3.5em}@{\,}w{l}{3.3em}
  @{\extracolsep{\fill}\quad}w{r}{3em}
  @{\extracolsep{0pt}\enspace}w{r}{3.5em}@{\,}w{l}{3.3em}@{}}
\toprule
& & \multicolumn{3}{c}{ID accuracy} & \multicolumn{3}{c}{Mean OOD accuracy}\\
\cmidrule(lr){3-5}\cmidrule(l){6-8}
Training set & Variant & Gain & \multicolumn{2}{c}{95\% CI} & Gain & \multicolumn{2}{c}{95\% CI}\\
\midrule
\multirow{2}{*}{Geometry3K} & Unstratified sampling & +5.32 & [+1.67, & +9.06] & +2.99 & [+2.05, & +3.91]\\
 & No additional premises & +4.83 & [+1.16, & +8.50] & +2.09 & [+1.17, & +3.01]\\
\cmidrule{1-8}
\multirow{2}{*}{MMK12} & Unstratified sampling & +3.84 & [+0.74, & +6.81] & +2.74 & [+1.87, & +3.59]\\
 & No additional premises & +6.06 & [+3.21, & +8.80] & +2.94 & [+2.08, & +3.78]\\
\bottomrule
\end{tabular*}
\endgroup

\end{minipage}\par\endgroup
\medskip

\Needspace{12\baselineskip}

\subsection{Branch coverage and proposal probabilities}

\begin{multicols}{2}
\raggedcolumns
\ifdefined\leftlinenumbers\leftlinenumbers\fi

Four unstratified answers include both branches with probability $1-W^4-(1-W)^4$, where $W$ is Base's probability of writing the proposal at the given prefix. This averages about 40\% on each dataset (\cref{tab:sbranchcoverage}). Drawing two answers per branch lets the student compare the teacher's proposal with its own alternatives at every accepted fork for the same sampling budget.

\par\medskip
\begingroup\ifdefined\nolinenumbers\nolinenumbers\fi
\noindent\begin{minipage}{\linewidth}
\centering
\captionof{table}{\textbf{Probability of sampling both branches (\%).} For four unstratified draws we average the coverage probability over fixed Base forks. Brackets give 95\% intervals from 10,000 bootstrap resamples of question families.}
\label{tab:sbranchcoverage}
\begingroup
\small
\setlength{\tabcolsep}{3pt}
\begin{tabular*}{\linewidth}[t]{@{\extracolsep{\fill}}lrr@{}}
\toprule
Dataset & Unstratified (95\% CI) & Two per branch\\
\midrule
Geometry3K & 40.15 [35.10, 45.23] & 100\\
MMK12      & 40.11 [35.05, 45.16] & 100\\
\bottomrule
\end{tabular*}
\endgroup

\end{minipage}\par\endgroup
\medskip

\paragraph{Learning from ties.}
Even when the branches tie, the four answers can give credit to the reasoning before or after the proposed step. Throughout training, all four rewards agreed at 72.0\% of accepted forks on Geometry3K and 54.8\% on MMK12. Only the prefix can then receive credit, positive if the common reward exceeds the question's history baseline and negative if it falls below.

\columnbreak
\ifdefined\rightlinenumbers\rightlinenumbers\fi

All four completion terms vanish, so no full answer needs a backward pass. When each branch has one correct answer and one error, the proposal again receives zero event credit, yet completion credit favors the correct answer on each side.

\paragraph{Proposal probability after training.}
We randomly selected 128 training images each from Geometry3K and MMK12 as experimental subsets. To see what the student would write after training, we score the teacher's exact proposal under each model given the same image, question and Base prefix (\cref{fig:sadoption}). In the displayed groups where Base answered correctly more often after the proposal, \method raised the mean log odds of writing it by $4.04$ on Geometry3K and $1.31$ on MMK12 relative to Base. SFT lowered the mean log odds by $2.65$ and $3.99$, respectively. A worked solution shows the next step along one route to the answer. By comparing the proposed step with other ways to continue from the student's own prefix, \method can reinforce an intermediate choice through the reward for the final answer. In \cref{fig:sadoption}(c), for example, the trained student is almost certain to continue $AB/AE=$ with~$BC/ED$~on~its~own.

\end{multicols}

\par\medskip
\begingroup\ifdefined\nolinenumbers\nolinenumbers\fi
\noindent\begin{minipage}{\linewidth}
\centering
\includegraphics[width=\textwidth,trim={0bp 3bp 0bp 9bp},clip]{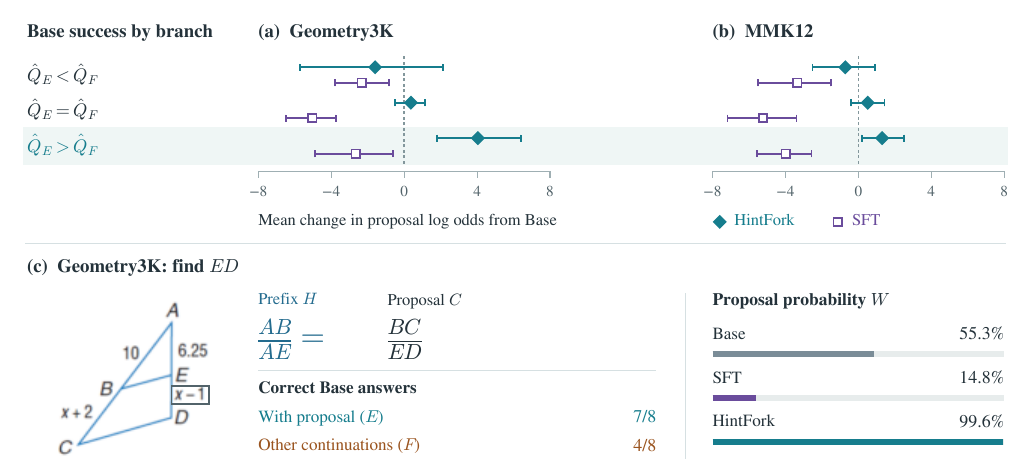}
\captionof{figure}[Proposal probability after training]{\textbf{Proposal probabilities before and after training.} At each fixed Base prefix $H$, Base wrote eight complete answers that begin with the teacher's exact proposal $C$ (branch $E$) and eight that do not (branch $F$). Rows in (a,b) group questions by Base's observed success rates in the two branches, $\hat Q_E$ and $\hat Q_F$. All three models score the same proposal tokens given the same image, question and prefix. Markers show the mean over questions of each trained model's change from Base in the log odds of writing $C$ next. Whiskers are pointwise 95\% percentile intervals from 10,000 bootstrap resamples of question families, with subsets held fixed.}
\label{fig:sadoption}
\end{minipage}\par\endgroup
\medskip

\clearpage

\begin{samepage}
\subsection{Qualitative analysis}
\Cref{fig:scases} shows four Geometry3K training examples. At each fork, the student tests the teacher's reading of the diagram against its own alternatives at the same prefix. In the second row, the teacher assigns 36 to $KL$, although the diagram labels $KN$ as 36. Both answers following the proposal fail, and both alternatives give the correct $y=11$. In the third row, both answers that write ``6'' followed by a line break succeed. Of the two alternatives, ``6 units'' gives the correct length and the other gives 9. The same fork gives positive event credit to the proposal and positive completion credit to a valid alternative.\par\nopagebreak
\addvspace{\intextsep}\nopagebreak
\begingroup\ifdefined\nolinenumbers\nolinenumbers\fi
\noindent\begin{minipage}{\textwidth}
\centering
\includegraphics[width=\textwidth]{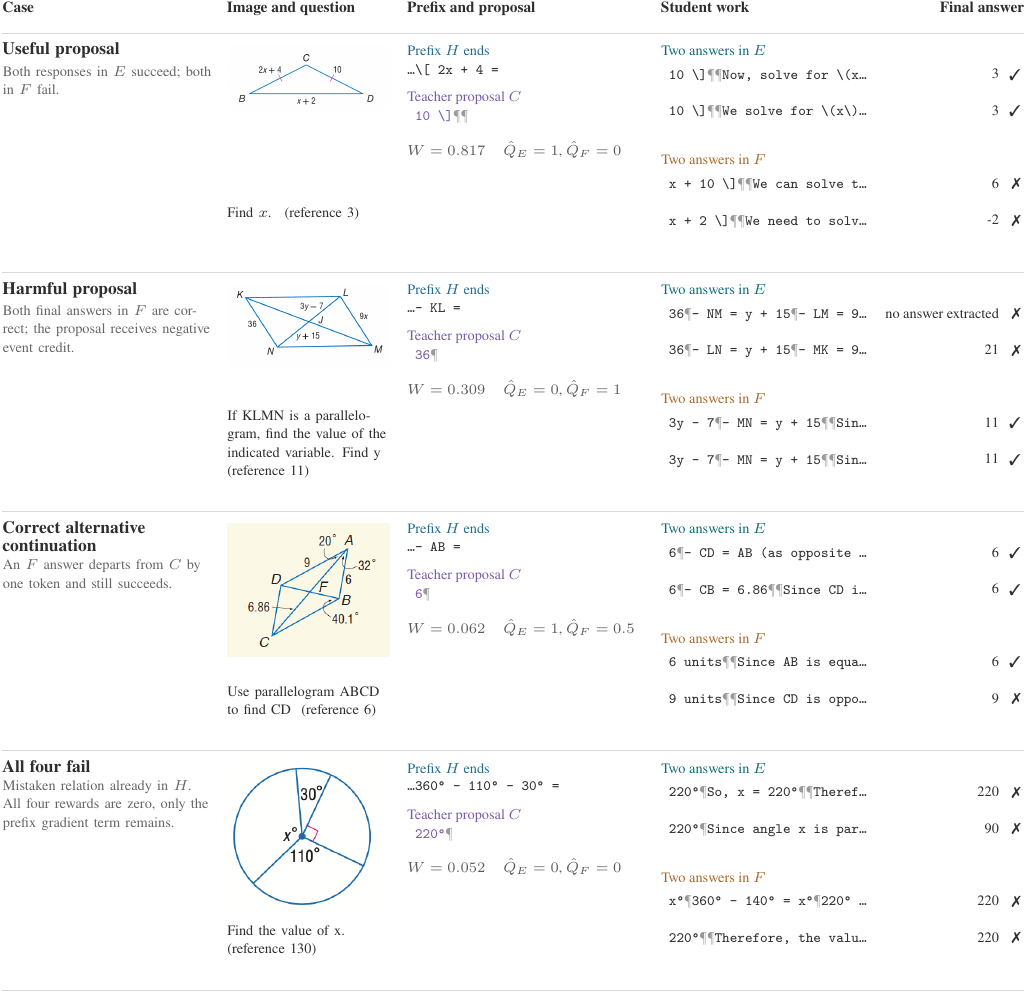}
\captionof{figure}{\textbf{Recorded feedback can favor, reject, or move beyond a proposal.} Top: both answers after $C$ succeed and both alternatives fail. Second: the proposal leads to failures while both alternatives succeed, giving negative event credit. Third: $F$ includes the successful expression ``6 units'' even though matching the proposal $C$ requires ``6'' followed by a line break. Bottom: an incorrect relation is already present in $H$; all four recorded rewards are zero, so local event and residual credit vanish while prefix credit against history remains. The paragraph symbol marks a newline in the recorded responses. In the bottom row, the proposal's final token encodes one line break (\textparagraph{}), and the token at the same position in the second $F$ answer encodes two (\textparagraph{}\textparagraph{}).}
\label{fig:scases}
\end{minipage}\par\endgroup
\end{samepage}

\begin{samepage}
\noindent The MMK12 triangle in \cref{fig:smmkcases} shows the value of testing a rare proposal. The teacher uses the bisector at $B$ to express $\angle ABC$ as $2\angle1$. At this prefix, the student would write the teacher's exact continuation only 2.6\% of the time. Both trials of the proposal reach the correct sum of $64^\circ$, and both alternatives fail.

In the Venn diagram, two answers start with the same correct interval $A=(0,2)$. One returns all of $A$ and the other finds the shaded set $A\setminus B=[1,2)$. Both alternatives express $A$ as an inequality and find the shaded set. Event credit favors the alternatives, while completion credit distinguishes the two answers after the shared step. In the bottom row of each figure, all four rewards agree, leaving only prefix credit. With the same history baseline of $0.5$, the prefix coefficient is $+0.5$ for the correct medians and $-0.5$ for the incorrect Geometry3K answers.\par\nopagebreak
\addvspace{\intextsep}\nopagebreak
\begingroup\ifdefined\nolinenumbers\nolinenumbers\fi
\noindent\begin{minipage}{\textwidth}
\centering
\includegraphics[width=\textwidth]{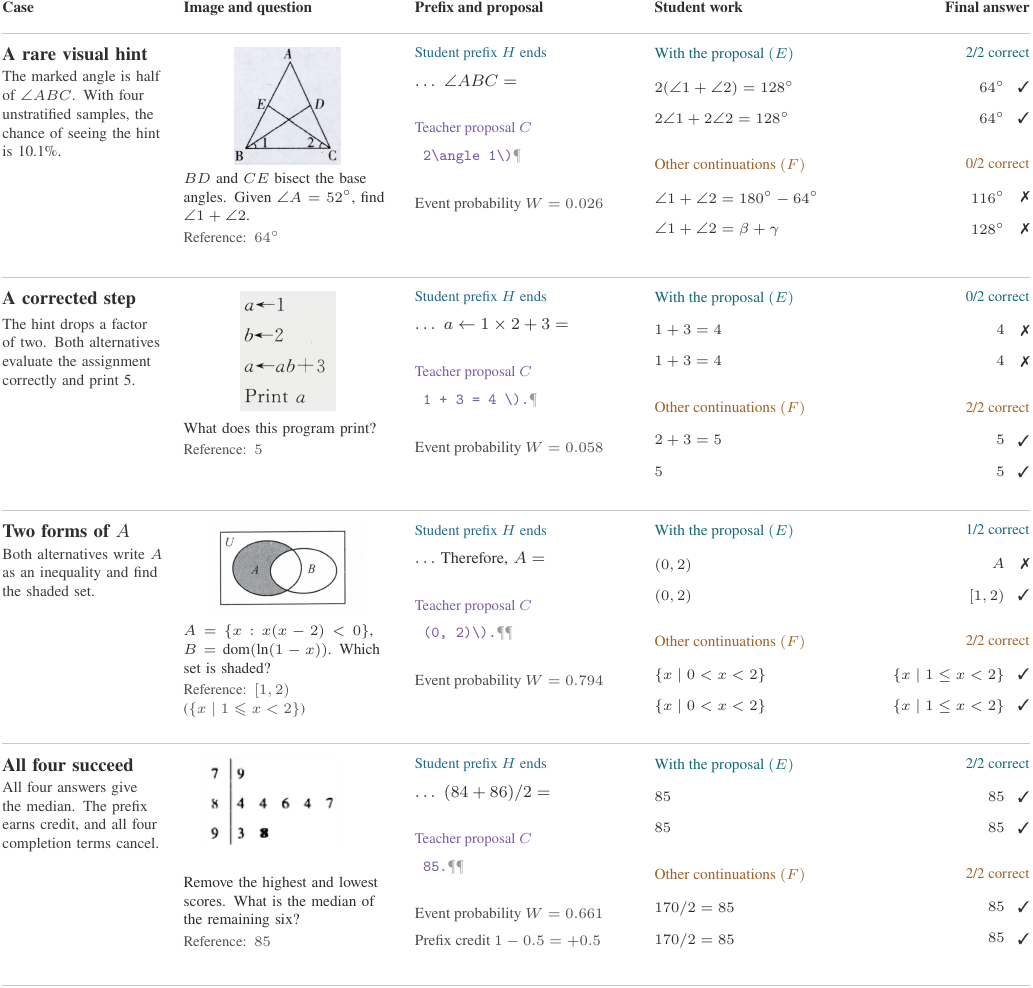}
\captionof{figure}[MMK12 training examples]{\textbf{How \method assigns credit on MMK12.} Four examples from the first three training epochs. At prefix $H$, the student writes the teacher's proposal $C$ next (event $E$) with probability $W$. Teacher proposals appear verbatim, with \textparagraph{} marking a line break. The student work column shows one step from each of four answers, two from $E$ and two from its complement $F$. In the Venn diagram, both alternatives express $A$ as an inequality and recover $A\setminus B$.
}
\label{fig:smmkcases}
\end{minipage}\par\endgroup
\end{samepage}

\clearpage
\section{Further Discussion of Related Methods}
\label{app:closest}
\begin{multicols}{2}
\raggedcolumns
\ifdefined\leftlinenumbers\leftlinenumbers\fi

\noindent\textbf{Defining the branches.}
MAPO addresses sparse rewards in deterministic environments with discrete actions. In its experiments on weakly supervised program synthesis, a program earns reward when executing it on a table returns the target answer. MAPO stores these programs so that rare successes continue to contribute to learning as exploration proceeds. Its policy gradient decomposition weights the contributions from programs inside and outside the memory by the probability mass of each set (Liang et al.~\cite{liang2018mapo}, Eq.~7).

\method asks how diagram annotations available during training can help a student learn to reason from the image and question alone. Suppose the student writes $AC^2=$ in a right triangle problem. A teacher uses the annotated side lengths to propose $6^2+8^2$. Before any answer is scored, the proposal defines one branch containing every continuation that begins with those tokens. The student samples answers from this branch and its exact complement, which includes the equally valid $36+64$. MAPO draws programs outside its memory by rejection, while \method computes $W$ as the product of the student's probabilities for the proposed tokens and samples the complement directly by drawing the first mismatch position $j$ with probability $m_j/(1-W)$. The difference in mean final rewards gives the proposed step credit according to how well the student does with it and with its alternatives. Equation~\eqref{eq:sfull} combines this event credit with credit for reaching the prefix and completing the answer. The resulting estimate of the student's own policy gradient is unbiased for every valid proposal, even when the student succeeds less often in the proposed branch than in its complement. When the two answers in a branch earn the same reward, the residual gradient terms for both full responses vanish exactly (Eq.~\ref{eq:sresidual}). Where MAPO uses memory to retain programs that have already earned reward, \method uses privileged visual information to choose which next step the student tests against its own alternatives.

\columnbreak
\ifdefined\rightlinenumbers\rightlinenumbers\fi
\noindent\textbf{Intervening in a student rollout.}
MInTRL~\cite{chen2026mintrl} helps a student explore beyond an early error. A judge corrects the earliest mistaken step in a generated segment and the student continues. The mean reward of ordinary rollouts supplies the regression baseline. TISD~\cite{lee2026tisd} uses an intervention to reach new prefixes for distillation. In a failed rollout, TISD substitutes the teacher's preferred token at the point of greatest disagreement and lets the student regenerate the suffix.

\method samples both branches at the same student prefix, and the difference in mean final rewards between them sets the sign of the proposal's event credit. In \cref{fig:scases}, the teacher assigns the length 36 to the wrong segment. Both answers that follow this reading fail and both sampled alternatives solve the problem. The teacher has identified a visual choice worth testing, and the student's outcomes give the mistaken reading negative event credit.

\smallskip
\noindent\textbf{Weighting teacher actions.}
AOPD~\cite{sabbaghi2026aopd} asks which teacher actions would help the student succeed. Its distillation objective weights each action by the teacher's probability of that action and its advantage under the student policy. AOPD estimates the update from ordinary student rollouts, using clipped ratios of teacher to student probabilities. In \method, the teacher chooses which step to test and the student supplies the branch probabilities for its policy gradient (\cref{tab:srelated-methods}). In the MMK12 triangle in \cref{fig:smmkcases}, the student would begin with the proposed step only 2.6\% of the time. With four ordinary draws at that prefix, the chance that even one starts with it is about 10\%. With \method, both answers beginning with the proposal reach the correct $64^\circ$, and both sampled alternatives fail. The proposal receives half the trials and keeps its 2.6\% weight in the student's expected reward at that prefix.

\end{multicols}
\par\addvspace{\smallskipamount}
\begingroup\ifdefined\nolinenumbers\nolinenumbers\fi
\noindent\begin{minipage}{\linewidth}
\centering
\captionsetup{singlelinecheck=false}
\captionof{table}{\textbf{Guidance in training.} In \method, the teacher's step defines the event to test. The student supplies exact branch probabilities.}
\label{tab:srelated-methods}
\begingroup
\small
\setlength{\tabcolsep}{2pt}
\begin{tabular*}{\linewidth}{@{\extracolsep{\fill}}llll@{}}
\toprule
Method & What guidance provides & Training samples & Learning signal \\
\midrule
MAPO & Stored programs that earned reward & Programs inside and outside the buffer & Policy gradient with clipped memory weight \\
MInTRL & A judge's correction to a student step & Ordinary and corrected rollouts & Advantage regression on both sets \\
TISD & Teacher's top token on a failed rollout & Original or regenerated student rollouts & Match the teacher's token predictions \\
AOPD & Teacher token probabilities & Ordinary student rollouts & Weight distillation by student advantage \\
\midrule
\textbf{\method} & A hypothesis from visual premises, & Conditional draws at the student's prefix & The reward gap sets the sign of step credit \\
 & posed before either branch is sampled & from the event and its exact complement & in the full, unbiased policy gradient estimate \\
\bottomrule
\end{tabular*}
\endgroup

\end{minipage}\par
\endgroup
\par\addvspace{\medskipamount}
\noindent\textbf{Outlook.}
Any model, expert, solver, or tool can propose a step without supplying probabilities. In every case, the student supplies the branch probabilities and learns from the rewards of its own answers. \textbf{This decouples proposal generation from policy optimization, allowing diverse sources of privileged information to shape the experiments without changing the student's learning objective.} We believe this flexibility opens new opportunities for scalable and generalizable visual reasoning by drawing on richer knowledge during training while preserving independence at deployment.


{\small\begin{thebibliography}{52}
\providecommand{\natexlab}[1]{#1}
\providecommand{\url}[1]{\texttt{#1}}
\expandafter\ifx\csname urlstyle\endcsname\relax
  \providecommand{\doi}[1]{doi: #1}\else
  \providecommand{\doi}{doi: \begingroup \urlstyle{rm}\Url}\fi

\bibitem[Agarwal et~al.(2024)Agarwal, Vieillard, Zhou, Stanczyk, Ramos~Garea,
  Geist, and Bachem]{agarwal2024gkd}
Rishabh Agarwal, Nino Vieillard, Yongchao Zhou, Piotr Stanczyk, Sabela
  Ramos~Garea, Matthieu Geist, and Olivier Bachem.
\newblock On-policy distillation of language models: Learning from
  self-generated mistakes.
\newblock In \emph{International Conference on Learning Representations}, pages
  21246--21263, 2024.

\bibitem[Ahmadian et~al.(2024)Ahmadian, Cremer, Gall{\'e}, Fadaee, Kreutzer,
  Pietquin, {\"U}st{\"u}n, and Hooker]{ahmadian2024rloo}
Arash Ahmadian, Chris Cremer, Matthias Gall{\'e}, Marzieh Fadaee, Julia
  Kreutzer, Olivier Pietquin, Ahmet {\"U}st{\"u}n, and Sara Hooker.
\newblock {Back to Basics: Revisiting REINFORCE Style Optimization for Learning
  from Human Feedback in LLMs}, 2024.
\newblock arXiv preprint arXiv:2402.14740.

\bibitem[Bai et~al.(2025)Bai, Chen, Liu, Wang, Ge, Song, Dang, Wang, Wang,
  Tang, Zhong, Zhu, Yang, Li, Wan, Wang, Ding, Fu, Xu, Ye, Zhang, Xie, Cheng,
  Zhang, Yang, Xu, and Lin]{bai2025qwen25vl}
Shuai Bai, Keqin Chen, Xuejing Liu, Jialin Wang, Wenbin Ge, Sibo Song, Kai
  Dang, Peng Wang, Shijie Wang, Jun Tang, Humen Zhong, Yuanzhi Zhu, Mingkun
  Yang, Zhaohai Li, Jianqiang Wan, Pengfei Wang, Wei Ding, Zheren Fu, Yiheng
  Xu, Jiabo Ye, Xi Zhang, Tianbao Xie, Zesen Cheng, Hang Zhang, Zhibo Yang,
  Haiyang Xu, and Junyang Lin.
\newblock {Qwen2.5-VL Technical Report}, 2025.
\newblock arXiv preprint arXiv:2502.13923.

\bibitem[Bousselham et~al.(2025)Bousselham, Kuehne, and
  Schmid]{bousselham2025vold}
Walid Bousselham, Hilde Kuehne, and Cordelia Schmid.
\newblock {VOLD: Reasoning Transfer from LLMs to Vision-Language Models via
  On-Policy Distillation}, 2025.
\newblock arXiv preprint arXiv:2510.23497.

\bibitem[Chen et~al.(2021)Chen, Tang, Qin, Liang, Liu, Xing, and
  Lin]{chen2021geoqa}
Jiaqi Chen, Jianheng Tang, Jinghui Qin, Xiaodan Liang, Lingbo Liu, Eric~P.
  Xing, and Liang Lin.
\newblock {GeoQA: A Geometric Question Answering Benchmark Towards Multimodal
  Numerical Reasoning}.
\newblock In \emph{Findings of the Association for Computational Linguistics:
  ACL-IJCNLP 2021}, pages 513--523, 2021.

\bibitem[Chen et~al.(2026)Chen, Tao, Friedland, Zhang, and
  Kong]{chen2026mintrl}
Mingyu Chen, Yefan Tao, Gerald Friedland, Xuezhou Zhang, and Chris Kong.
\newblock {MInTRL: Off-policy Intervention can boost On-policy RL}, 2026.
\newblock arXiv preprint arXiv:2609.12419.

\bibitem[Deng et~al.(2025)Deng, Bansal, Yin, Peng, Wang, and
  Chang]{deng2025openvlthinker}
Yihe Deng, Hritik Bansal, Fan Yin, Nanyun Peng, Wei Wang, and Kai-Wei Chang.
\newblock {OpenVLThinker: Complex Vision-Language Reasoning via Iterative
  SFT-RL Cycles}, 2025.
\newblock arXiv preprint arXiv:2503.17352.

\bibitem[Grathwohl et~al.(2018)Grathwohl, Choi, Wu, Roeder, and
  Duvenaud]{grathwohl2018relax}
Will Grathwohl, Dami Choi, Yuhuai Wu, Geoffrey Roeder, and David Duvenaud.
\newblock Backpropagation through the void: Optimizing control variates for
  black-box gradient estimation.
\newblock In \emph{International Conference on Learning Representations}, 2018.

\bibitem[Greensmith et~al.(2004)Greensmith, Bartlett, and
  Baxter]{greensmith2004variance}
Evan Greensmith, Peter~L. Bartlett, and Jonathan Baxter.
\newblock Variance reduction techniques for gradient estimates in reinforcement
  learning.
\newblock \emph{Journal of Machine Learning Research}, 5:\penalty0 1471--1530,
  2004.

\bibitem[Guan et~al.(2023)Guan, Liu, Wu, Xian, Li, Liu, Wang, Chen, Huang,
  Yacoob, Manocha, and Zhou]{guan2024hallusionbench}
Tianrui Guan, Fuxiao Liu, Xiyang Wu, Ruiqi Xian, Zongxia Li, Xiaoyu Liu, Xijun
  Wang, Lichang Chen, Furong Huang, Yaser Yacoob, Dinesh Manocha, and Tianyi
  Zhou.
\newblock {HallusionBench: An Advanced Diagnostic Suite for Entangled Language
  Hallucination and Visual Illusion in Large Vision-Language Models}, 2023.
\newblock arXiv preprint arXiv:2310.14566.

\bibitem[Hinton et~al.(2015)Hinton, Vinyals, and Dean]{hinton2015distilling}
Geoffrey Hinton, Oriol Vinyals, and Jeff Dean.
\newblock Distilling the knowledge in a neural network, 2015.
\newblock NIPS 2014 Deep Learning Workshop.

\bibitem[Hu et~al.(2022)Hu, Shen, Wallis, Allen-Zhu, Li, Wang, Wang, and
  Chen]{hu2022lora}
Edward~J. Hu, Yelong Shen, Phillip Wallis, Zeyuan Allen-Zhu, Yuanzhi Li, Shean
  Wang, Lu Wang, and Weizhu Chen.
\newblock {LoRA}: Low-rank adaptation of large language models.
\newblock In \emph{International Conference on Learning Representations}, 2022.

\bibitem[Huang et~al.(2025)Huang, Jia, Zhai, Cao, Ye, Zhao, Xu, Tang, Hu, and
  Lin]{huang2025visionr1}
Wenxuan Huang, Bohan Jia, Zijie Zhai, Shaosheng Cao, Zheyu Ye, Fei Zhao, Zhe
  Xu, Xu Tang, Yao Hu, and Shaohui Lin.
\newblock {Vision-R1: Incentivizing Reasoning Capability in Multimodal Large
  Language Models}, 2025.
\newblock arXiv preprint arXiv:2503.06749.

\bibitem[Kool et~al.(2019)Kool, van Hoof, and Welling]{kool2019baseline}
Wouter Kool, Herke van Hoof, and Max Welling.
\newblock {Buy 4 REINFORCE Samples, Get a Baseline for Free!}
\newblock In \emph{ICLR Deep Reinforcement Learning meets Structured Prediction
  Workshop}, 2019.

\bibitem[Lee et~al.(2026)Lee, Amankos, Kim, Yoon, Jin, and Lee]{lee2026tisd}
Taeckyung Lee, Rinat Amankos, Jeonghye Kim, Hyungjun Yoon, Woogyeol Jin, and
  Sung-Ju Lee.
\newblock {TISD: On-Policy Self-Distillation with Trajectory Intervention},
  2026.
\newblock arXiv preprint arXiv:2609.30878.

\bibitem[Liang et~al.(2018)Liang, Norouzi, Berant, Le, and Lao]{liang2018mapo}
Chen Liang, Mohammad Norouzi, Jonathan Berant, Quoc Le, and Ni Lao.
\newblock {Memory Augmented Policy Optimization for Program Synthesis and
  Semantic Parsing}, 2018.
\newblock arXiv preprint arXiv:1807.02322.

\bibitem[Liu et~al.(2023)Liu, Li, Wu, and Lee]{liu2023visualinstruction}
Haotian Liu, Chunyuan Li, Qingyang Wu, and Yong~Jae Lee.
\newblock {Visual Instruction Tuning}, 2023.
\newblock arXiv preprint arXiv:2304.08485.

\bibitem[Liu et~al.(2025{\natexlab{a}})Liu, Farina, and Ozdaglar]{liu2025uft}
Mingyang Liu, Gabriele Farina, and Asuman Ozdaglar.
\newblock {UFT: Unifying Supervised and Reinforcement Fine-Tuning},
  2025{\natexlab{a}}.
\newblock arXiv preprint arXiv:2505.16984.

\bibitem[Liu et~al.(2019)Liu, Regier, Tripuraneni, Jordan, and
  McAuliffe]{liu2019rao}
Runjing Liu, Jeffrey Regier, Nilesh Tripuraneni, Michael~I. Jordan, and Jon
  McAuliffe.
\newblock {Rao-Blackwellized Stochastic Gradients for Discrete Distributions}.
\newblock In \emph{Proceedings of the 36th International Conference on Machine
  Learning}, pages 4023--4031. PMLR, 2019.

\bibitem[Liu et~al.(2026)Liu, Lv, Li, Zhu, Wang, Zhang, Chen, Li, Li, Gao, and
  Wu]{liu2026vaopd}
Ruiqi Liu, Xiaolei Lv, Gengsheng Li, Ximo Zhu, Zhiheng Wang, Zhengbo Zhang,
  Junkai Chen, Zhiheng Li, Bo Li, Jun Gao, and Shu Wu.
\newblock {Visual-Advantage On-Policy Distillation for Vision-Language Models},
  2026.
\newblock arXiv preprint arXiv:2605.21924.

\bibitem[Liu et~al.(2025{\natexlab{b}})Liu, Ni, Wu, Du, Dou, Wang, Pang, and
  Shieh]{liu2025noisyrollout}
Xiangyan Liu, Jinjie Ni, Zijian Wu, Chao Du, Longxu Dou, Haonan Wang, Tianyu
  Pang, and Michael~Qizhe Shieh.
\newblock {NoisyRollout: Reinforcing Visual Reasoning with Data Augmentation},
  2025{\natexlab{b}}.
\newblock arXiv preprint arXiv:2504.13055.

\bibitem[Lopez-Paz et~al.(2016)Lopez-Paz, Bottou, Sch{\"o}lkopf, and
  Vapnik]{lopezpaz2016unifying}
David Lopez-Paz, L{\'e}on Bottou, Bernhard Sch{\"o}lkopf, and Vladimir Vapnik.
\newblock Unifying distillation and privileged information.
\newblock In \emph{International Conference on Learning Representations}, 2016.

\bibitem[Loshchilov and Hutter(2019)]{loshchilov2019adamw}
Ilya Loshchilov and Frank Hutter.
\newblock Decoupled weight decay regularization.
\newblock In \emph{International Conference on Learning Representations}, 2019.

\bibitem[Lu et~al.(2021)Lu, Gong, Jiang, Qiu, Huang, Liang, and
  Zhu]{lu2021intergps}
Pan Lu, Ran Gong, Shibiao Jiang, Liang Qiu, Siyuan Huang, Xiaodan Liang, and
  Song-Chun Zhu.
\newblock {Inter-GPS: Interpretable Geometry Problem Solving with Formal
  Language and Symbolic Reasoning}, 2021.
\newblock arXiv preprint arXiv:2105.04165.

\bibitem[Lu et~al.(2023)Lu, Bansal, Xia, Liu, Li, Hajishirzi, Cheng, Chang,
  Galley, and Gao]{lu2024mathvista}
Pan Lu, Hritik Bansal, Tony Xia, Jiacheng Liu, Chunyuan Li, Hannaneh
  Hajishirzi, Hao Cheng, Kai-Wei Chang, Michel Galley, and Jianfeng Gao.
\newblock {MathVista: Evaluating Mathematical Reasoning of Foundation Models in
  Visual Contexts}, 2023.
\newblock arXiv preprint arXiv:2310.02255.

\bibitem[Lyu et~al.(2026)Lyu, Gong, Gao, Shang, Ou, Zong, Zhu, Sun, Qin, and
  Hu]{lyu2026mbpo}
Shuai Lyu, Yuning Gong, Ruiling Gao, Xiaoran Shang, Zhonghong Ou, Ping Zong,
  Yifan Zhu, Yuan Sun, Yang Qin, and Peng Hu.
\newblock {Multi-Branch Policy Optimization for Multimodal Large Language
  Models}, 2026.
\newblock arXiv preprint arXiv:2608.07581.

\bibitem[Meng et~al.(2025)Meng, Du, Liu, Zhou, Lu, Fu, Han, Shi, Wang, He,
  Zhang, Luo, Qiao, Zhang, and Shao]{meng2025mmeureka}
Fanqing Meng, Lingxiao Du, Zongkai Liu, Zhixiang Zhou, Quanfeng Lu, Daocheng
  Fu, Tiancheng Han, Botian Shi, Wenhai Wang, Junjun He, Kaipeng Zhang, Ping
  Luo, Yu Qiao, Qiaosheng Zhang, and Wenqi Shao.
\newblock {MM-Eureka: Exploring the Frontiers of Multimodal Reasoning with
  Rule-based Reinforcement Learning}, 2025.
\newblock arXiv preprint arXiv:2503.07365.

\bibitem[Mohamed et~al.(2020)Mohamed, Rosca, Figurnov, and
  Mnih]{mohamed2020montecarlo}
Shakir Mohamed, Mihaela Rosca, Michael Figurnov, and Andriy Mnih.
\newblock {Monte Carlo} gradient estimation in machine learning.
\newblock \emph{Journal of Machine Learning Research}, 21\penalty0
  (132):\penalty0 1--62, 2020.

\bibitem[Nath et~al.(2025)Nath, Lau, Gunjal, Sharma, Baharte, and
  Hendryx]{nath2025guide}
Vaskar Nath, Elaine Lau, Anisha Gunjal, Manasi Sharma, Nikhil Baharte, and Sean
  Hendryx.
\newblock {Adaptive Guidance Accelerates Reinforcement Learning of Reasoning
  Models}, 2025.
\newblock arXiv preprint arXiv:2506.13923.

\bibitem[Owen(2013)]{owen2013montecarlo}
Art~B. Owen.
\newblock \emph{{Monte Carlo} theory, methods and examples}.
\newblock \url{https://artowen.su.domains/mc/}, 2013.

\bibitem[Qiao et~al.(2024)Qiao, Tan, Dong, Wu, Sun, Song, GongQue, Lei, Wei,
  Zhang, Qiao, Zhang, Zong, Xu, Diao, Bao, Li, and Zhang]{qiao2024wemath}
Runqi Qiao, Qiuna Tan, Guanting Dong, Minhui Wu, Chong Sun, Xiaoshuai Song,
  Zhuoma GongQue, Shanglin Lei, Zhe Wei, Miaoxuan Zhang, Runfeng Qiao, Yifan
  Zhang, Xiao Zong, Yida Xu, Muxi Diao, Zhimin Bao, Chen Li, and Honggang
  Zhang.
\newblock {We-Math: Does Your Large Multimodal Model Achieve Human-like
  Mathematical Reasoning?}, 2024.
\newblock arXiv preprint arXiv:2407.01284.

\bibitem[Qiu et~al.(2026)Qiu, Li, Zhang, Gong, and Tan]{qiu2026opdaha}
Chenhao Qiu, Dawei Li, Yechao Zhang, Lei Gong, and Zhen Tan.
\newblock {OPD-Aha}: From linguistic momentum to visual reflection in
  multimodal on-policy distillation, 2026.
\newblock arXiv preprint arXiv:2609.16459.

\bibitem[Sabbaghi et~al.(2026)Sabbaghi, Pappas, Hassani, and
  Javanmard]{sabbaghi2026aopd}
Mahdi Sabbaghi, George Pappas, Hamed Hassani, and Adel Javanmard.
\newblock {When to Follow the Teacher: Advantage-Based On-Policy Distillation},
  2026.
\newblock arXiv preprint arXiv:2610.31563.

\bibitem[Shao et~al.(2024)Shao, Wang, Zhu, Xu, Song, Bi, Zhang, Zhang, Li, Wu,
  and Guo]{shao2024deepseekmath}
Zhihong Shao, Peiyi Wang, Qihao Zhu, Runxin Xu, Junxiao Song, Xiao Bi, Haowei
  Zhang, Mingchuan Zhang, Y.~K. Li, Y. Wu, and Daya Guo.
\newblock {DeepSeekMath: Pushing the Limits of Mathematical Reasoning in Open
  Language Models}, 2024.
\newblock arXiv preprint arXiv:2402.03300.

\bibitem[Song et~al.(2026)Song, Li, Xiao, and Suo]{song2026pivot}
Xinxin Song, Siyuan Li, Tingxiong Xiao, and Jinli Suo.
\newblock {Anchoring What Matters: A Dual-Level Learning Framework for
  Visually-Grounded Multimodal Reasoning}, 2026.
\newblock arXiv preprint arXiv:2609.18057.

\bibitem[Sutton et~al.(1999)Sutton, McAllester, Singh, and
  Mansour]{sutton1999policygradient}
Richard~S. Sutton, David~A. McAllester, Satinder~P. Singh, and Yishay Mansour.
\newblock Policy gradient methods for reinforcement learning with function
  approximation.
\newblock In \emph{Advances in Neural Information Processing Systems}, pages
  1057--1063. MIT Press, 1999.

\bibitem[Tucker et~al.(2017)Tucker, Mnih, Maddison, Lawson, and
  Sohl-Dickstein]{tucker2017rebar}
George Tucker, Andriy Mnih, Chris~J. Maddison, John Lawson, and Jascha
  Sohl-Dickstein.
\newblock {REBAR}: Low-variance, unbiased gradient estimates for discrete
  latent variable models.
\newblock In \emph{Advances in Neural Information Processing Systems}, pages
  2627--2636. Curran Associates, Inc., 2017.

\bibitem[Vapnik and Vashist(2009)]{vapnik2009privileged}
Vladimir Vapnik and Akshay Vashist.
\newblock A new learning paradigm: Learning using privileged information.
\newblock \emph{Neural Networks}, 22\penalty0 (5--6):\penalty0 544--557, 2009.

\bibitem[Wang et~al.(2025)Wang, Qu, Huang, Chu, Lin, and
  Chen]{wang2025vlrethinker}
Haozhe Wang, Chao Qu, Zuming Huang, Wei Chu, Fangzhen Lin, and Wenhu Chen.
\newblock {VL-Rethinker: Incentivizing Self-Reflection of Vision-Language
  Models with Reinforcement Learning}, 2025.
\newblock arXiv preprint arXiv:2504.08837.

\bibitem[Wang et~al.(2024)Wang, Pan, Shi, Lu, Zhan, and Li]{wang2024mathvision}
Ke Wang, Junting Pan, Weikang Shi, Zimu Lu, Mingjie Zhan, and Hongsheng Li.
\newblock {Measuring Multimodal Mathematical Reasoning with MATH-Vision
  Dataset}, 2024.
\newblock arXiv preprint arXiv:2402.14804.

\bibitem[Wang et~al.(2026)Wang, Xiong, Lin, Hu, Wang, Wang, Zhang, and
  Chu]{wang2026vgpo}
Zengbin Wang, Feng Xiong, Liang Lin, Xuecai Hu, Yong Wang, Yanlin Wang, Man
  Zhang, and Xiangxiang Chu.
\newblock {Visually-Guided Policy Optimization for Multimodal Reasoning}, 2026.
\newblock arXiv preprint arXiv:2604.09349.

\bibitem[Weihs et~al.(2021)Weihs, Jain, Liu, Salvador, Lazebnik, Kembhavi, and
  Schwing]{weihs2021bridging}
Luca Weihs, Unnat Jain, Iou-Jen Liu, Jordi Salvador, Svetlana Lazebnik,
  Aniruddha Kembhavi, and Alex Schwing.
\newblock Bridging the imitation gap by adaptive insubordination.
\newblock In \emph{Advances in Neural Information Processing Systems}, pages
  19134--19146. Curran Associates, Inc., 2021.

\bibitem[Williams(1992)]{williams1992reinforce}
Ronald~J. Williams.
\newblock Simple statistical gradient-following algorithms for connectionist
  reinforcement learning.
\newblock \emph{Machine Learning}, 8:\penalty0 229--256, 1992.

\bibitem[Yan et~al.(2025)Yan, Li, Hu, Wang, Cui, Qu, Cheng, and
  Zhang]{yan2025luffy}
Jianhao Yan, Yafu Li, Zican Hu, Zhi Wang, Ganqu Cui, Xiaoye Qu, Yu Cheng, and
  Yue Zhang.
\newblock {Learning to Reason under Off-Policy Guidance}.
\newblock In \emph{Advances in Neural Information Processing Systems}, pages
  129799--129828. Curran Associates, Inc., 2025.

\bibitem[Yang et~al.(2025)Yang, He, Pan, Jiang, Deng, Yang, Lu, Yin, Rao, Zhu,
  Zhang, and Chen]{yang2025r1onevision}
Yi Yang, Xiaoxuan He, Hongkun Pan, Xiyan Jiang, Yan Deng, Xingtao Yang, Haoyu
  Lu, Dacheng Yin, Fengyun Rao, Minfeng Zhu, Bo Zhang, and Wei Chen.
\newblock {R1-Onevision: Advancing Generalized Multimodal Reasoning through
  Cross-Modal Formalization}, 2025.
\newblock arXiv preprint arXiv:2503.10615.

\bibitem[Yu et~al.(2025)Yu, Zhang, Zhu, Yuan, Zuo, Yue, Dai, Fan, Liu, Liu,
  Liu, Lin, Lin, Ma, Sheng, Tong, Zhang, Zhang, Zhang, Zhu, Zhu, Chen, Chen,
  Wang, Yu, Song, Wei, Zhou, Liu, Ma, Zhang, Yan, Qiao, Wu, and
  Wang]{yu2025dapo}
Qiying Yu, Zheng Zhang, Ruofei Zhu, Yufeng Yuan, Xiaochen Zuo, Yu Yue, Weinan
  Dai, Tiantian Fan, Gaohong Liu, Lingjun Liu, Xin Liu, Haibin Lin, Zhiqi Lin,
  Bole Ma, Guangming Sheng, Yuxuan Tong, Chi Zhang, Mofan Zhang, Wang Zhang,
  Hang Zhu, Jinhua Zhu, Jiaze Chen, Jiangjie Chen, Chengyi Wang, Hongli Yu,
  Yuxuan Song, Xiangpeng Wei, Hao Zhou, Jingjing Liu, Wei-Ying Ma, Ya-Qin
  Zhang, Lin Yan, Mu Qiao, Yonghui Wu, and Mingxuan Wang.
\newblock {DAPO: An Open-Source LLM Reinforcement Learning System at Scale},
  2025.
\newblock arXiv preprint arXiv:2503.14476.

\bibitem[Yue et~al.(2025)Yue, Chen, Lu, Zhao, Wang, Yue, Song, and
  Huang]{yue2025does}
Yang Yue, Zhiqi Chen, Rui Lu, Andrew Zhao, Zhaokai Wang, Yang Yue, Shiji Song,
  and Gao Huang.
\newblock {Does Reinforcement Learning Really Incentivize Reasoning Capacity in
  LLMs Beyond the Base Model?}
\newblock In \emph{Advances in Neural Information Processing Systems}, pages
  64304--64339. Curran Associates, Inc., 2025.

\bibitem[Zhai et~al.(2026)Zhai, Chen, Li, Li, Lai, Huang, and
  Zhu]{zhai2026latentaction}
Fuxiang Zhai, Sixiang Chen, Yingjin Li, Shuaibo Li, Jianyu Lai, Tengjun Huang,
  and Lei Zhu.
\newblock {Latent Action Control for Reasoning-Guided Unified Image
  Generation}, 2026.
\newblock arXiv preprint arXiv:2605.16961.

\bibitem[Zhang et~al.(2025{\natexlab{a}})Zhang, Huang, Yao, Liu, Zhang, Lu, and
  Tao]{zhang2025r1vl}
Jingyi Zhang, Jiaxing Huang, Huanjin Yao, Shunyu Liu, Xikun Zhang, Shijian Lu,
  and Dacheng Tao.
\newblock {R1-VL: Learning to Reason with Multimodal Large Language Models via
  Step-wise Group Relative Policy Optimization}, 2025{\natexlab{a}}.
\newblock arXiv preprint arXiv:2503.12937.

\bibitem[Zhang et~al.(2024)Zhang, Jiang, Zhang, Lin, Guo, Qiu, Zhou, Lu, Chang,
  Gao, and Li]{zhang2024mathverse}
Renrui Zhang, Dongzhi Jiang, Yichi Zhang, Haokun Lin, Ziyu Guo, Pengshuo Qiu,
  Aojun Zhou, Pan Lu, Kai-Wei Chang, Peng Gao, and Hongsheng Li.
\newblock {MathVerse: Does Your Multi-modal LLM Truly See the Diagrams in
  Visual Math Problems?}, 2024.
\newblock arXiv preprint arXiv:2403.14624.

\bibitem[Zhang et~al.(2025{\natexlab{b}})Zhang, Huang, Li, Ni, Chen, and
  Oymak]{zhang2025bread}
Xuechen Zhang, Zijian Huang, Yingcong Li, Chenshun Ni, Jiasi Chen, and Samet
  Oymak.
\newblock {BREAD: Branched Rollouts from Expert Anchors Bridge SFT \& RL for
  Reasoning}.
\newblock In \emph{Advances in Neural Information Processing Systems}, pages
  107278--107304. Curran Associates, Inc., 2025{\natexlab{b}}.

\bibitem[Zhao et~al.(2026)Zhao, Xie, Liu, Huang, Pang, Chen, and
  Grover]{zhao2026opsd}
Siyan Zhao, Zhihui Xie, Mengchen Liu, Jing Huang, Guan Pang, Feiyu Chen, and
  Aditya Grover.
\newblock {Self-Distilled Reasoner: On-Policy Self-Distillation for Large
  Language Models}, 2026.
\newblock arXiv preprint arXiv:2601.18734.

\end{thebibliography}
}
\end{document}